\documentclass[journal]{IEEEtran}
\usepackage{amsmath,amssymb,amsfonts}
\usepackage{graphicx}
\usepackage{booktabs}
\usepackage{array}
\usepackage{cite}
\usepackage{url}
\usepackage[caption=false,font=footnotesize]{subfig}
\usepackage[hidelinks,setpagesize=false]{hyperref}
\graphicspath{{figures/}}

\newtheorem{theorem}{Theorem}
\newtheorem{proposition}{Proposition}
\newtheorem{lemma}{Lemma}
\newtheorem{corollary}{Corollary}
\newtheorem{definition}{Definition}
\newtheorem{problem}{Problem}
\newtheorem{assumption}{Assumption}
\newtheorem{remark}{Remark}
\newcommand{\markend}{\nobreak\hfill$\triangle$}
\newenvironment{proof}{\par\noindent\textbf{Proof.}\ }{\hfill$\square$\par}
\newcommand{\ee}{\mathrm{e}}
\DeclareMathOperator{\image}{Im}
\DeclareMathOperator{\real}{Re}

\begin{document}

\title{Path Following for Formations: Guiding Vector Fields in Relative
Coordinates}

\author{Nicol\'as Ryzhov Rando, Jos\'e Hinojosa Hidalgo, Jes\'us Bautista
Villar, and H\'ector Garc\'ia de Marina%
\thanks{N. Ryzhov Rando, J. Hinojosa Hidalgo, J. Bautista Villar and
H. Garc\'ia de Marina are with the Department of Computer Engineering,
Automation and Robotics, and with the Instituto de Matem\'aticas de la
Universidad de Granada, University of Granada, Granada 18071, Spain.}%
\thanks{Corresponding author: H. Garc\'ia de Marina (e-mail:
hgdemarina@ugr.es).}}

\maketitle

\begin{abstract}
Formation control laws stabilize a desired shape, but do not design the
transient towards it. Under the classical displacement-based law, the initial
condition and the graph impose the transient, and robots may collide, even pairs
that never sense each other. We bring path following to formation control. The
designer chooses a path for the sensed relative positions, and the robots follow
it with a guiding vector field calculated from relative measurements and one
shared scalar, the path parameter. The error converges exponentially and every
pair of robots, neighbors or not, keeps a distance above a bound known before
the maneuver, no matter how the path parameter evolves. Hence, this evolution is
a design input: the reference travels at commanded speeds, holds, moves
backwards, and waits for a stopped or slow team, whose error stays bounded. The
classical law is the particular case whose path nobody chose. These results
extend to any dimension. In the plane, for any graph, we construct paths that
tolerate the largest uncertainty in the initial condition. Unicycles align their
headings with the field without a speed reference. Simulations of $100$
differential-drive robots, and an experiment with four that estimate relative
positions on board, illustrate the results.
\end{abstract}


\section{Introduction}
\begin{figure*}[t]
	\centering
	\subfloat[Classical law. Robots 1 and 3, which never sense each other,
	collide: their relative position $p_1-p_3$ runs into the red disc, which is
	centered at the origin, i.e., at $p_1=p_3$. The sensed relative positions
	$z_{12}$ and $z_{32}$ also pass close to the red
	disc.]{\includegraphics{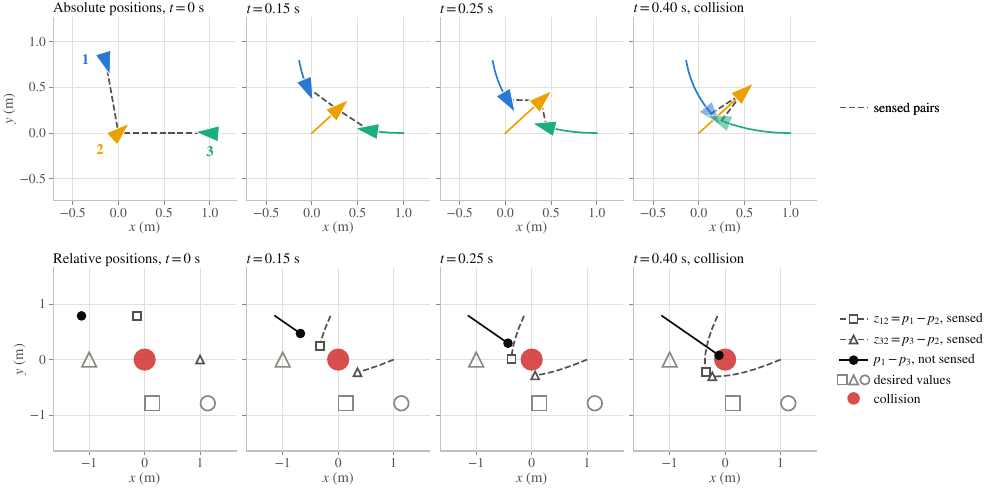}}\\[2pt]
	\subfloat[Guiding vector field. The path turns the triangle rigidly by half
	a turn, so that every relative position travels along half a circle of its
	own around the red disc, and the robots never come
	close.]{\includegraphics{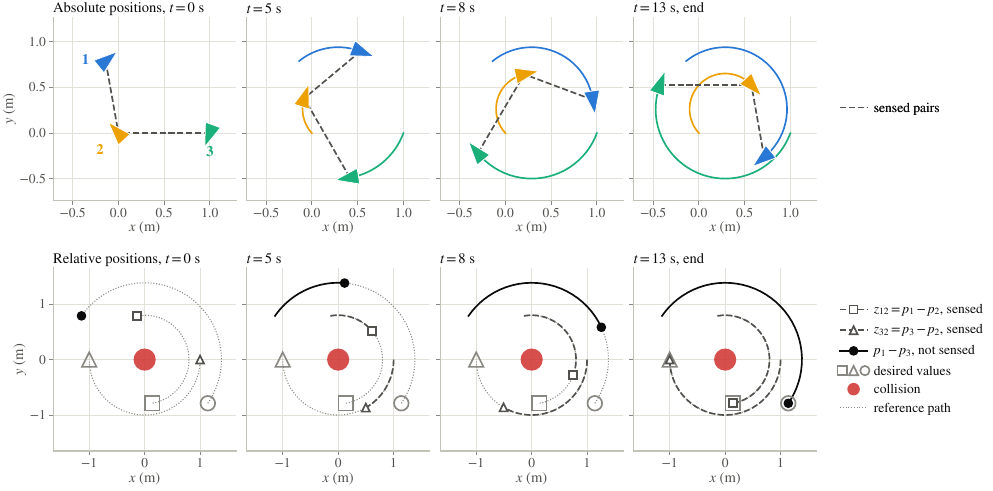}}
	\caption{Three robots on the path graph 1--2--3 start at the vertices of a
	triangle with no symmetry, and the team must turn this triangle by half a
	turn; each robot is drawn as an arrowhead along its direction of motion. In
	each part, the top row draws the absolute
	positions with the trails of the motion, and the bottom row the relative
	positions in the plane, where two robots collide when their relative
	position enters the red disc; the gray markers are the desired relative
	positions.}
	\label{fig: lead}
\end{figure*}

Distributed formation control enables a team of robots to display a geometric
shape from the local interactions among its members \cite{oh2015survey}. In
displacement-based formation control, neighboring robots measure their relative
positions with respect to a common orientation. In the classical law, a
consensus protocol \cite{ren2007information}, each robot moves along the sum of
the errors between the measured and the desired relative positions of its
neighbors, and the team converges exponentially fast to the desired shape on
any connected sensing graph. However, the classical law only specifies where
the robots end. How they travel there, i.e., the transient, is imposed by the
initial condition and the graph. We will see that the relative positions travel
along a superposition of straight lines, each line at its own rate, which is
fixed by the graph, and the robots may collide on the way. For example, in
Fig.~\ref{fig: lead}(a) three robots must turn their triangle by half a turn,
and the two robots that never sense each other collide.

The common remedy is a reactive term that modifies a nominal law for the robots
within sensing range, e.g., a velocity obstacle \cite{vandenberg2011reciprocal}
or a barrier certificate \cite{wang2017safety}. A barrier certificate keeps the
distance of every pair of robots above a minimum that is known before the
maneuver. However, the modified law may stop the team at an undesired
equilibrium \cite{reis2021control}, i.e., the reactive term cancels the nominal
law and the robots stop before they reach the desired shape. Navigation
functions avoid these equilibria \cite{koditschek1990robot}, also for teams of
robots \cite{dimarogonas2006feedback}: their only minimum is the desired
configuration, and their other critical points are saddles, which attract a set
of initial conditions of measure zero. Nevertheless, in all these remedies the
transient is not designed: the closed loop and the initial condition decide on
which side two robots pass each other and how fast they move. For example, the
field of a navigation function vanishes at its saddles, and the robots can move
arbitrarily slowly near them. In contrast, prescribed-performance designs do
specify a transient: they keep the errors of the edges of a tree inside funnels
that are chosen in advance
\cite{verginis2019robust}, and in \cite{charitidou2024edge} a funnel per edge
makes the relative positions satisfy temporal-logic tasks within windows of
time. However, these funnels specify the transient of the
sensed relative positions edge by edge, and the pairs that are not neighbors
are not part of any specification.

The usual way to prescribe the transient for the whole team is a
\emph{trajectory}, i.e., a reference for the positions of the robots, or for
their relative positions, that is given as a function of time. Planners
calculate collision-free trajectories for all the robots before the maneuver
\cite{turpin2014capt,honig2018trajectory,luis2019trajectory}, and braids
specify how the robots pass each other \cite{diazmercado2017multirobot}; model
predictive control and other online optimizations replan the trajectories over a
receding horizon from the current state of the team
\cite{dunbar2006distributed,alonsomora2017multirobot}, and each new plan is
again a function of time. A planned trajectory that the robots track is in open
loop with respect to the team, i.e., it leaves behind the robots that are
delayed or stopped, and the clearances of the plan may no longer hold.
Replanning closes the loop, at the price of an optimization that is solved
during the maneuver; to avoid collisions, its constraints involve the positions
of every pair of robots that may collide, neighbors or not, and its guarantees
hold as long as the problem remains feasible. For a single system, model
predictive
path-following and contouring control also optimize the evolution of a path
parameter \cite{faulwasser2016nonlinear,lam2010model,romero2022model}, i.e., the
reference is a path, but how it is traveled is again the output of an
optimization that is solved during the maneuver.

Formation control also admits references that vary in time. Leaders
translate, rotate and scale a formation in affine formation control
\cite{zhao2018affine}, the weights of the consensus protocol translate a
displacement-based formation \cite{demarina2021maneuvering}, and time-varying
formation control changes the desired relative positions with time and uses
their derivatives as a feedforward \cite{dong2015timevarying}. In bearing-based
maneuvering, the target formation is a translated and scaled copy of one shape
that the leaders drive in time, and a condition on the initial errors
guarantees that no two robots collide, neighbors or not
\cite{zhao2016bearing,zhao2017translational}. In all these works, the
reference fixes both the shapes that the team traverses and the instants at
which the team traverses these shapes. These instants do not react to the
robots, or they react only through an optimization that is solved online.
Moreover, in affine formation control and in bearing-based maneuvering the
shapes are restricted to a family, i.e., to the affine images or to the
translated and scaled copies of one shape.

For a single robot, \emph{path following} removes the limitations of
trajectory tracking \cite{aguiar2008performance}: the reference is a geometric
object, given either as the zero set of some functions or by a
parametrization. With a parametrization, maneuvering separates the path from
how its parameter evolves \cite{skjetne2004robust}. Maneuvering was applied to
a formation of marine craft that follows a path in absolute coordinates
\cite{skjetne2002formation}, and in coordinated path following every vehicle
follows its own path while the neighbors synchronize their path parameters
\cite{ghabcheloo2009coordinated}. Guiding vector fields solve the
path-following problem for mobile robots from an implicit description of the
path \cite{kapitanyuk2018guiding}; when the path is given by a parametrization
and its parameter is an additional coordinate in closed loop with the robot,
the field has no singularities and the point that guides the robot adapts to
the robot, e.g., the point waits for the robot \cite{yao2021singularity}. In the
multi-robot extensions of these fields, every robot follows a path in absolute
coordinates while the
neighbors exchange their path parameters \cite{yao2023guiding}, and the
collisions are handled by an additional reactive field
\cite{li2026singularity}.

In this paper, we focus on path following in relative coordinates: the designer
chooses a \emph{reference path} for the vector of the sensed relative positions
of the whole team, and the reference path ends at the desired shape. The design
of the path cannot be avoided. Indeed, we prove with a topological argument that
no locally Lipschitz time-invariant feedback of the relative positions
stabilizes the desired shape without collisions from every collision-free
initial condition. Hence, somebody must choose the side on
which two robots pass each other, and we choose it in the path. Since the path
is in relative coordinates, it prescribes the shapes that the team traverses and
not where the team is. For example, in the bottom row of Fig.~\ref{fig:
lead}(b), the path takes every relative position along half a circle around the
disc of collisions,
so that the robots pass each other without meeting. In contrast with the
path-following works above, the path does not live in absolute coordinates; in
contrast with time-varying formation control, it is a path and not a trajectory;
and in contrast with funnels, it is one curve for the whole team and not one per
edge.

We give the path by a parametrization, and a guiding vector field extended
with the path parameter makes the team converge to the path and travel along the
path, as the field
of \cite{yao2021singularity} does for a single robot. The path parameter is not
a clock: it is the position of the reference along the path, and the reference
advances, holds or moves backwards in closed loop with the robots. The velocity
that the
field commands to each robot has two terms: the first one makes the team travel
along the path at the rate of the path parameter, and the second one corrects
the deviation from the path. Since the path prescribes relative positions only,
no robot needs its own position, and a drift that is common to all the robots,
e.g., a wind, changes neither the shapes that the team traverses nor the path
parameter. Each robot only needs the relative positions of its neighbors and the
path parameter; in the simplest strategy, one robot integrates the path
parameter and broadcasts it to the others. No optimization is solved during the
maneuver.

There are five main contributions in this paper:
\begin{itemize}
	\item A guiding vector field in relative coordinates takes the team to any
	reference path, for any connected graph and from every initial condition. We
	prove that the path-following error converges exponentially fast with the
	rate of the classical law, i.e., designing the transient does not slow the
	convergence down. Since the relative position of any two robots is a linear
	function of the sensed ones, the distance of every pair of robots, neighbors
	or not, has a lower bound that is calculated before the maneuver. If the
	error starts below a known value, then no two robots collide, and the robots
	pass each other on the sides that the path prescribes.
	\item The classical law is a particular case of our design. We prove that it
	is our controller for the path that the initial condition and the graph
	impose, traveled in open loop, and that the paths of this family are the only
	ones for which the robots do not need the path parameter. In other words, a
	team that runs
	the classical law already follows a path, but nobody chose it.
	\item The evolution of the path parameter is a design input. We prove that
	the convergence and the bounds do not depend on how the path parameter evolves.
	Hence, the designer is free to choose this evolution, e.g., the reference
	follows a speed profile, holds or moves backwards on command, or travels a
	closed path indefinitely; a common velocity that drives the whole team does not
	change the convergence or the bounds either. Moreover, what matters is the
	speed of
	the robots relative to each other, not their common speed. If the team is
	slowed down by a common unknown factor, the path parameter advances more
	slowly than commanded, and the team travels the same path more slowly, with an
	error whose
	bound vanishes as the path parameter reacts more strongly to the robots; if the
	team is stopped, the reference stops at a distance from the team that is known
	before the
	maneuver, however long the stop. Only the differences of speed among the
	robots deform the shape and, if they are small with respect to the rate of
	convergence, the error stays bounded.
	\item The path is designed for any graph and for an initial condition that is
	only known to belong to a set. A path must start at the initial condition,
	which is
	hardly known precisely; we prove that a path serves a ball of initial
	conditions around a nominal one, and we call the radius of this ball the
	\emph{tolerance} of the path. Then, we give a recipe that every robot
	calculates for any graph and any two shapes: the team expands, turns while it
	morphs, and contracts. The tolerance of the resulting path is the largest that
	any path admits, at the
	price of expanding the formation.
	\item Unicycles follow the field with relative positions measured on board
	and without a speed reference. Each robot only needs to measure where its
	neighbors are with respect to itself, along a common orientation, and it
	controls the center of its axle by aligning its heading with the field. If its
	motors deliver less than commanded, the robot is slower, and the path parameter
	adapts to this slowdown as to any other.
\end{itemize}
The first three contributions extend directly to any dimension, since they only
involve the incidence matrix and norms. For conciseness and clarity, we present
them on the plane, whose geometry we exploit to design the path and to control
unicycles.

We illustrate the results in simulations of a team of $100$ small
differential-drive robots, where we compare our controller with the classical
law and with the path parameter driven by time, also when some robots freeze. We
also present an experiment with four of these robots, which estimate the
relative positions on board, from the distances that ultra-wideband radios
measure and from their odometry, i.e., the measurements are not emulated by
subtracting the positions given by a motion-capture system, and there is no
external positioning system.

This paper has been organized in the following way. Section~\ref{sec: pre}
states the problem together with the path of the classical law,
Section~\ref{sec: field} presents the guiding vector field,
Section~\ref{sec: prog} the evolution of the path parameter, Section~\ref{sec:
path} the design of
the path, and Section~\ref{sec: uni} unicycles. Section~\ref{sec: sim} presents
the simulations and the experiment, Section~\ref{sec: dis} discusses the
formulation and its
limitations, and Section~\ref{sec: con} concludes the paper.

\section{Preliminaries and problem formulation}
\label{sec: pre}
\subsection{Notation and graph theory}
We consider teams of $N\geq2$ robots on the plane, which we identify with
$\mathbb{C}$, and we represent the imaginary unit by $\iota$. Given
$x,y\in\mathbb{C}^q$, we denote by $x^H$ the conjugate transpose of $x$, by
$\|x\|$ its Euclidean norm, and by $\langle x,y\rangle:=\real\{x^Hy\}$ the
standard inner product of $x$ and $y$ as vectors of $\mathbb{R}^{2q}$. We
denote by $A^\dagger$ the Moore--Penrose pseudoinverse of the matrix $A$, by
$|\mathcal{X}|$ the cardinality of the set $\mathcal{X}$, and by
$\mathbf{1}_q\in\mathbb{R}^q$ the all-one column vector.

A \emph{graph} $\mathcal{G}=(\mathcal{V},\mathcal{E})$ consists of the node set
$\mathcal{V}=\{1,\dots,N\}$ and the ordered edge set
$\mathcal{E}\subseteq\mathcal{V}\times\mathcal{V}$. For an edge
$\mathcal{E}_k=(i,j)$ we call its first and second elements the \emph{tail} and
the \emph{head}, respectively, and the set $\mathcal{N}_i$ contains the
neighbors of the node $i$. In this paper we deal with connected
\emph{undirected} graphs, i.e., both robots of an edge measure their relative
position, and we
choose one of the two directions for each edge to construct the \emph{incidence
matrix} $B\in\mathbb{R}^{N\times|\mathcal{E}|}$, with $b_{ik}=+1$ if $i$ is the
tail of $\mathcal{E}_k$, $b_{ik}=-1$ if $i$ is its head, and $b_{ik}=0$
otherwise. The Laplacian matrix $L=BB^{\top}$ has the eigenvalues
$0=\lambda_1<\lambda_2\leq\dots\leq\lambda_N$, and the \emph{edge Laplacian}
$L_e:=B^{\top}B$ has the same nonzero eigenvalues as $L$ \cite{zelazo2011edge}.

\subsection{The classical law and its path}
We codify the position of each robot $i\in\mathcal{V}$ in $p_i\in\mathbb{C}$,
and we stack all the positions in the \emph{configuration}
$p\in\mathbb{C}^N$. Until Section~\ref{sec: uni}, where we will deal with
unicycles,
we model the robots with the single-integrator dynamics
\begin{equation}
	\dot p_i = u_i, \quad \forall i\in\mathcal{V},
	\label{eq: dyn}
\end{equation}
where $u_i\in\mathbb{C}$ is the control action of robot $i$. The robots do not
know their positions. Robot $i$ only measures the relative positions
$z_{ij}:=p_i-p_j$, $j\in\mathcal{N}_i$, and, as in every displacement-based
formation \cite{oh2015survey}, all the robots express them with respect to a
common orientation. We stack the \emph{sensed relative positions} in
\begin{equation}
	z := B^{\top}p \in \mathcal{Z} := \image B^{\top},
	\label{eq: z}
\end{equation}
whose $k$th element is $z_{ij}$ for $\mathcal{E}_k=(i,j)$, and we call
$\mathcal{Z}$ the \emph{relative coordinates} of the team. Since $\mathbf{1}_N$
spans the kernel of $B^{\top}$, the space $\mathcal{Z}$ has dimension $N-1$, and
$z$
determines $p$ up to a translation. Note that if $\mathcal{G}$ is a tree, then
$\mathcal{Z}=\mathbb{C}^{N-1}$; otherwise, the elements of $z$ add up to zero
around every cycle of the graph. The team is at the \emph{desired shape} when
$p$ is a translation of a \emph{reference shape} $p^*\in\mathbb{C}^N$ without
coincident robots, i.e., when $z=z_f:=B^{\top}p^*$.

The classical displacement-based formation control law \cite{oh2015survey} is
\begin{equation}
	u_i = -k\sum_{j\in\mathcal{N}_i}\left(z_{ij} - z^f_{ij}\right),
	\label{eq: ucl}
\end{equation}
where $k>0$ is a gain and $z^f_{ij}:=p_i^*-p_j^*$ are the elements of $z_f$.
Its compact form is $\dot p =
-kB(z-z_f)$, and since $\dot z=B^{\top}\dot p$, we arrive at
\begin{equation}
	\dot z = -kL_e(z-z_f).
	\label{eq: zcl}
\end{equation}
The matrix $L_e$ maps $\mathcal{Z}$ into itself, where it has orthonormal
eigenvectors $v_l$ with the eigenvalues $\lambda_l\geq\lambda_2$,
$l\in\{2,\dots,N\}$. Therefore, the solution of (\ref{eq: zcl}) is
\begin{equation}
	z(t) = z_f + \sum_{l=2}^N\alpha_l\,\ee^{-k\lambda_lt}\,v_l, \quad
	\alpha_l:=v_l^H\big(z(0)-z_f\big),
	\label{eq: zmodes}
\end{equation}
and $z(t)\to z_f$ exponentially fast for every $z(0)\in\mathcal{Z}$.

\begin{remark}
	\label{rem: lines}
	The solution (\ref{eq: zmodes}) tells what the classical law does during
	the transient. The relative positions travel along a superposition of
	straight lines, one per eigenvector of $L_e$, and each line is traveled at
	its own rate $k\lambda_l$, which is in open loop. The lines and their rates
	are imposed by the initial condition and the graph, and the gain $k$ only
	scales time.
\end{remark}

\subsection{The robots that are not neighbors}
The relative position between any two robots, neighbors or not, is a linear
function of $z$. Let $\mathrm{b}_{ij}\in\mathbb{R}^N$ have $+1$ in its $i$th
entry, $-1$ in its $j$th entry and zeros elsewhere. Since
$\mathrm{b}_{ij}\perp\mathbf{1}_N$ and the graph is connected, we have that
$\mathrm{b}_{ij}\in\image B$, i.e., there are vectors
$a\in\mathbb{R}^{|\mathcal{E}|}$ with $Ba=\mathrm{b}_{ij}$, and every one of
them gives $p_i-p_j=\mathrm{b}_{ij}^{\top}p=a^{\top}B^{\top}p=a^{\top}z$. We
choose the one with the least norm, $a_{ij}:=B^\dagger\mathrm{b}_{ij}\in\image
B^{\top}$, so that
\begin{equation}
	p_i - p_j = a_{ij}^{\top}z, \quad \forall i,j\in\mathcal{V}.
	\label{eq: pairs}
\end{equation}
For example, for the path graph 1--2--3 with $\mathcal{E}=\{(1,2),(3,2)\}$
we have that $a_{13}=[1 \;\, -1]^{\top}$, i.e., $p_1-p_3=z_{12}-z_{32}$, which
nobody measures. The squared norm
\begin{equation}
	r_{ij} := \|a_{ij}\|^2 = \mathrm{b}_{ij}^{\top}L^\dagger \mathrm{b}_{ij}
	\label{eq: rij}
\end{equation}
is known as the \emph{effective resistance} between $i$ and $j$
\cite{klein1993resistance,ghosh2008minimizing}, which also measures the
uncertainty of $p_i-p_j$ when it is estimated from noisy relative measurements
\cite{barooah2008estimation}. It satisfies $r_{ij}\leq2/\lambda_2$, it is not
larger than the number of edges of the shortest path between $i$ and $j$, and
adding edges to the graph does not increase it \cite{ghosh2008minimizing}.

The robots $i$ and $j$ collide when $p_i=p_j$. Then, according to (\ref{eq:
pairs}), the \emph{collision set} in the relative coordinates is
\begin{equation}
	\mathcal{C} := \bigcup_{i<j}\left\{z\in\mathcal{Z} \, : \, a_{ij}^{\top}z =
	0\right\},
	\label{eq: C}
\end{equation}
i.e., a union of $N(N-1)/2$ subspaces of which only $|\mathcal{E}|$ are
measured by some robot. Since $a_{ij}\in\mathcal{Z}$, the distance from
$z\in\mathcal{Z}$ to $\mathcal{C}$ has the closed form
\begin{equation}
	\Delta(z) := \min_{i<j}\frac{|a_{ij}^{\top}z|}{\sqrt{r_{ij}}},
	\label{eq: Delta}
\end{equation}
i.e., the smallest ratio $|p_i-p_j|/\sqrt{r_{ij}}$ among all the pairs.

\subsection{Reference paths}
The classical law (\ref{eq: ucl}) compares the relative positions with the
constant $z_f$. Our strategy is to compare them with a point of a designed
path, where the point is not a function of time fixed before the maneuver.
\begin{definition}
	\label{def: path}
	A \emph{reference path} is a continuously differentiable map
	$z^*:\mathbb{R}\to\mathcal{Z}$ with $z^*(w)=z_f$ for all $w\geq1$, whose
	derivative $\tau(w):=\frac{\mathrm{d}z^*}{\mathrm{d}w}(w)$ is locally
	Lipschitz. It is a \emph{transition} from $\bar z\in\mathcal{Z}$ if also
	$z^*(w)=\bar z$ for all $w\leq0$. The \emph{clearance} of the pair $(i,j)$
	and the \emph{tolerance} of the path are, respectively,
	\begin{equation}
		c^*_{ij} := \inf_{w\in\mathbb{R}}|a_{ij}^{\top}z^*(w)|, \quad \Delta^* :=
		\inf_{w\in\mathbb{R}}\Delta\big(z^*(w)\big).
		\label{eq: clearance}
	\end{equation}
	\markend
\end{definition}

We call $w$ the \emph{path parameter} and $\tau(w)$ the \emph{tangent} of the
path. According to (\ref{eq: pairs}), the clearance $c^*_{ij}$ is the smallest
distance between the robots $i$ and $j$ that the path prescribes, whether they
sense each other or not, and it is calculated before the maneuver from the path
alone. The tolerance is the distance in $\mathcal{Z}$ from the path to the
collision set, and exchanging the two infima in (\ref{eq: clearance}) with
(\ref{eq: Delta}) gives $\Delta^*=\min_{i<j}c^*_{ij}/\sqrt{r_{ij}}$. Note that
a transition is constant outside $[0,1]$, so its infima are minima over
$[0,1]$ and $\tau(0)=\tau(1)=0$, i.e., the team starts and ends the path at
rest. A convenient way of writing a path is a curve of configurations $p(w)$,
which gives $z^*(w)=B^{\top}p(w)$; nevertheless, the robots never track $p(w)$.
The constant map $z^*(w)=z_f$ is also a reference path.
\begin{lemma}
	\label{lem: pairs}
	Let $z^*$ be a reference path. Then, for all $z\in\mathcal{Z}$,
	$w\in\mathbb{R}$ and $i\neq j$,
	\begin{equation}
		|p_i-p_j| = |a_{ij}^{\top}z| \geq c^*_{ij}-\sqrt{r_{ij}}\,\|z-z^*(w)\|.
		\label{eq: lemma}
	\end{equation}
	In particular, if $\|z-z^*(w)\|<\Delta^*$, then $z\notin\mathcal{C}$.
\end{lemma}
\begin{proof}
	The triangle and the Cauchy--Schwarz inequalities give
	$|a_{ij}^{\top}z|\geq|a_{ij}^{\top}z^*(w)|-\|a_{ij}\|\|z-z^*(w)\|$, where
	$|a_{ij}^{\top}z^*(w)|\geq c^*_{ij}\geq\sqrt{r_{ij}}\,\Delta^*$ and
	$\|a_{ij}\|=\sqrt{r_{ij}}$.
\end{proof}
Geometrically, Lemma~\ref{lem: pairs} states that the tube of radius $\Delta^*$
around the reference path does not meet the collision set, so no two robots
collide while $z$ stays inside it. Hence, the collisions of all the pairs
become a property of the path together with a bound of the distance to it.

\subsection{Problem formulation}
Let us specify the information that the robots use. Before the maneuver, the
graph, the reference shape, the path and the gains are known to every robot,
which calculates from them the functions of the path parameter that it needs.
During the maneuver, robot $i$ measures
the relative positions $z_{ij}$, $j\in\mathcal{N}_i$, and it receives one
scalar shared by the team, the path parameter $w$, together with its rate.
Hence, the control action of robot $i$ has the form
\begin{equation}
	u_i = \kappa_i\big(\{z_{ij}\}_{j\in\mathcal{N}_i}, w, \dot w\big),
	\label{eq: info}
\end{equation}
where $\kappa_i$ is designed before the maneuver. Note that, whatever the
number of robots, the only information in (\ref{eq: info}) that robot $i$
does not measure during the maneuver is one scalar and its rate. The rate of
$w$ may depend on the relative positions of the whole team, since the path
parameter must react to the robots; Section~\ref{sec: controller} discusses how
the robots calculate this rate.
\begin{problem}
	\label{prob}
	Consider $N$ robots (\ref{eq: dyn}), a reference shape $p^*$, and
	$z(0)\in\mathcal{Z}_0$, where
	$\mathcal{Z}_0\subset\mathcal{Z}\setminus\mathcal{C}$ is a known set. Design a
	reference path $z^*$, control actions of the form (\ref{eq: info}), and the
	dynamics of the path parameter, such that for every
	$z(0)\in\mathcal{Z}_0$:
	\begin{enumerate}
		\item[i)] $z(t)$ converges exponentially fast to the reference path, and
		$z(t)\to z_f$ as $t\to\infty$;
		\item[ii)] $|p_i(t)-p_j(t)|\geq\beta_{ij}(t)>0$ for all $t\geq0$ and
		\emph{all} the pairs $i\neq j$, where the bounds $\beta_{ij}$ are
		\emph{known before the maneuver};
		\item[iii)] the point of the path that guides the team is not a function
		of time fixed before the maneuver: the rate of the path parameter is a
		design input, and it reacts to the relative positions of the
		robots.\markend
	\end{enumerate}
\end{problem}

By \emph{known before the maneuver} we mean calculated from the graph, the
reference shape, the path, the gains and $\mathcal{Z}_0$, without measurements
during the maneuver. Note that $\mathcal{Z}_0=\{z(0)\}$ for an initial
condition that is known precisely. We first solve Problem~\ref{prob} for a
given path, and then we design the path.

\section{A guiding vector field for the formation}
\label{sec: field}
\subsection{The controller}
\label{sec: controller}
Consider a reference path $z^*$ as in Definition~\ref{def: path}. Before the
maneuver, robot $i$ stores the reference of its own edges, i.e.,
$z^*_{ij}(w)$, $j\in\mathcal{N}_i$, and its \emph{feedforward} velocity
$f_i(w)\in\mathbb{C}$, which is the $i$th element of
\begin{equation}
	f(w) := (B^\dagger)^{\top}\tau(w),
	\label{eq: f}
\end{equation}
i.e., the velocities with the least norm that move the relative positions
along the path; for a path written as a curve of configurations $p(w)$ with
zero centroid, $f=\frac{\mathrm{d}p}{\mathrm{d}w}$. We propose the control
actions
\begin{equation}
	u_i = \dot w\,f_i(w) -
	k\sum_{j\in\mathcal{N}_i}\left(z_{ij}-z^*_{ij}(w)\right),
	\label{eq: u}
\end{equation}
where the path parameter $w$ has the dynamics
\begin{equation}
	\dot w = c\,\nu(w) + k_w\,g(w)\,\langle\tau(w),\phi\rangle, \quad w(0)=0,
	\label{eq: w}
\end{equation}
with the gains $k>0$ and $k_w\geq0$, the \emph{path-following error}
$\phi:=z-z^*(w)\in\mathcal{Z}$, and the normalization
$g(w):=(1+\|\tau(w)\|^2)^{-1}$. The \emph{nominal rate}
$\nu:\mathbb{R}\to\mathbb{R}_{\geq0}$ is a globally Lipschitz function, and the
\emph{command} $c(t)\in[-1,1]$ is a piecewise continuous signal that is known
to all the robots, with $c=1$ unless otherwise stated. The compact form of
(\ref{eq: u}) is $u=\dot w\,f(w)-kB\phi$. We call $z^*(w)$ the
\emph{reference} and the last term of (\ref{eq: w}) the \emph{reaction}, and we
call \emph{lag} the error of a team that is behind the reference.

Let us discuss the role of each term. The first term of (\ref{eq: u}),
$\dot w\,f_i(w)$, is a feedforward that \emph{propagates} the team along the
path at the rate of the path parameter. The second term \emph{converges} to the
path: it is the classical law (\ref{eq: ucl}) where the constant $z_f$ has been
replaced by the point $z^*(w)$ of the path. As in
\cite{yao2021singularity}, the path parameter is an additional coordinate that
is in closed loop with the robots through the last term of (\ref{eq: w}).
Indeed, $\langle\tau,\phi\rangle=-\frac{1}{2}\frac{\partial}{\partial
w}\|z-z^*(w)\|^2$, so if the robots are behind the reference, i.e.,
$\langle\tau,\phi\rangle<0$, then $\dot w<c\,\nu(w)$, i.e., the path parameter
advances more slowly than commanded, holds, or even moves backwards, and if the
robots are ahead, then the path parameter advances faster than commanded; the
gain $k_w$ is the rate
at which the reference returns to the team. Moreover, with respect to the field
of \cite{yao2021singularity}, the propagation follows the actual rate $\dot w$
and not the nominal $1$, as in maneuvering designs \cite{skjetne2004robust};
we will see that the propagation at the actual rate $\dot w$ is what decouples
the path-following error from the
evolution of the path parameter, and what makes the whole team slow down when
some robots do.

\begin{remark}
	\label{rem: cases}
	Two particular cases of (\ref{eq: u})--(\ref{eq: w}) are worth mentioning.
	For $k_w=0$, the path parameter is driven by time alone, and (\ref{eq: u}) is a
	time-varying formation law \cite{dong2015timevarying}. In this case, the rate
	(\ref{eq: w}) only depends on $w$ and on the command $c$, which is known to all
	the robots; hence, if the robots agree on the instant at which the maneuver
	starts, every robot integrates (\ref{eq: w}) on its own, and the robots do not
	exchange the path parameter. For the constant path $z^*(w)=z_f$, we have that
	$\tau=0$, and (\ref{eq: u}) is the
	classical law (\ref{eq: ucl}).
\end{remark}

Regarding the information that each robot needs,
$\langle\tau,\phi\rangle=\sum_k\langle\tau_k,\phi_k\rangle$ has one term per
edge, which is calculated by one robot of that edge, and all the terms are
added along a spanning tree to the robot that integrates (\ref{eq: w}) and
broadcasts $w$ together with its rate $\dot w$. For example, for the path
graph 1--2--3 only robot 2 measures both edges; therefore, it integrates
(\ref{eq: w}) and sends $w$ and $\dot w$ to robots 1 and 3. One robot that
integrates (\ref{eq: w}) and broadcasts $w$ and $\dot w$ is the
simplest strategy, but not the only one. For example, each robot can
integrate its own copy of (\ref{eq: w}), with the sum restricted to the edges
that it measures, so that the path parameter is not communicated at all; the
robots can agree on their copies with their neighbors, sending one scalar to
each of them; each robot can estimate the whole sum $\langle\tau,\phi\rangle$
with a dynamic average consensus among neighbors \cite{kia2015dynamic}; and
the robots can compensate the delay of the broadcast with the rate $\dot w$.
These strategies differ in what the robots exchange, and which one suits a
team depends on its number of robots and on the topology of its network. In
the rest of the paper, we use the simplest one, and the analysis takes $w$ and
$\dot w$ as received without delay, so that it focuses on the core idea, i.e.,
a path parameter in closed loop with the robots. The distributed computation
of the path parameter is a topic on its own.

\subsection{Convergence and collision avoidance}
We first calculate the dynamics of the relative positions.
\begin{lemma}
	\label{lem: closed}
	Under the control actions (\ref{eq: u}), the sensed relative positions
	satisfy
	\begin{equation}
		\dot z = \dot w\,\tau(w) - kL_e\,\phi,
		\label{eq: zdot}
	\end{equation}
	and the centroid of the team is constant.
\end{lemma}
\begin{proof}
	From the compact form of (\ref{eq: u}) we have that $\dot z=B^{\top}u=\dot w\,
	B^{\top}(B^\dagger)^{\top}\tau-kB^{\top}B\phi$. The matrix
	$B^{\top}(B^\dagger)^{\top}$ is the orthogonal projector onto $\image
	B^{\top}$, and $\tau(w)\in\mathcal{Z}$
	because
	$z^*(w)\in\mathcal{Z}$ for all $w$; thus, we arrive at (\ref{eq: zdot}).
	Finally, $\sum_iu_i=0$ since $\mathbf{1}_N^{\top}B=0$ and
	$B^\dagger\mathbf{1}_N=0$.
\end{proof}
Let us see in which sense (\ref{eq: u})--(\ref{eq: w}) is a guiding vector
field. In the space of $(z,w)\in\mathcal{Z}\times\mathbb{R}$, where the path is
the curve $\{(z^*(w),w):w\in\mathbb{R}\}$, (\ref{eq: zdot}) and (\ref{eq: w})
give
\begin{equation*}
	\begin{bmatrix}\dot z\\ \dot w\end{bmatrix} = \dot w
	\begin{bmatrix}\tau(w)\\ 1\end{bmatrix} +
	\begin{bmatrix}-kL_e\phi\\ 0\end{bmatrix}.
\end{equation*}
The first term is tangent to the curve, and the second one decreases the
distance to the point $z^*(w)$ of the curve, since $L_e$ is positive definite
on $\mathcal{Z}$; i.e., the field propagates along the path and converges to
it, as the guiding vector fields do. Moreover, the field has no singular points
outside the path: the last entry of the field is $\dot w$, so the field vanishes
only if $\dot w=0$, and then $kL_e\phi=0$, i.e., $\phi=0$; hence, the field only
vanishes on the path, where the reference holds, i.e., where $c\,\nu(w)=0$. With
respect to the field
of \cite{yao2021singularity}, the gains of its converging term are replaced by
$kL_e$, which is what makes the control action of each robot a sum over its
neighbors.

Now we are ready to state the main result.
\begin{theorem}
	\label{thm: main}
	Consider $N$ robots (\ref{eq: dyn}) with a connected graph, a reference path
	$z^*$ as in Definition~\ref{def: path}, and the control actions (\ref{eq: u})
	with (\ref{eq: w}). Then, for every initial configuration
	$p(0)\in\mathbb{C}^N$, every nominal rate $\nu$, every command $c$ and every
	gain $k_w\geq0$:
	\begin{enumerate}
		\item[i)] $\|\phi(t)\|\leq\|\phi(0)\|\,\ee^{-k\lambda_2t}$ for all $t\geq0$,
		i.e., the path-following error converges exponentially fast to zero.
		\item[ii)] For every pair of robots $i\neq j$, neighbors or not, and for
		all $t\geq0$,
		\begin{equation}
			|p_i(t)-p_j(t)| \geq
			c^*_{ij}-\sqrt{r_{ij}}\,\|\phi(0)\|\,\ee^{-k\lambda_2t}.
			\label{eq: bound}
		\end{equation}
		\item[iii)] If $\phi(0)=0$, then $z(t)=z^*(w(t))$ with $\dot
		w=c\,\nu(w)$, i.e., a team that starts on the path stays on it and travels
		as commanded.
		\item[iv)] If $\|\phi(0)\|<\Delta^*$, then no two robots collide, and the
		angle between $p_i(t)-p_j(t)$ and $a_{ij}^{\top}z^*(w(t))$ stays below $\pi/2$
		for every pair, i.e., the robots pass each other on the sides that the path
		prescribes.
		\item[v)] If $c(t)=1$ for all $t\geq t_c$ and $\nu(w)>0$ for all $w<1$,
		then $z(t)\to z_f$ as $t\to\infty$. Moreover, if $\nu(w)\geq\nu_{\min}>0$
		for all $w\leq1$, then there is a finite time $T$ such that $w(t)\geq1$ for
		all $t\geq T$; from then on, (\ref{eq: u}) is the classical law (\ref{eq:
		ucl}) and $\|z(t)-z_f\|\leq\|\phi(0)\|\,\ee^{-k\lambda_2t}$.
	\end{enumerate}
\end{theorem}
\begin{proof}
	See Appendix~\ref{app: main}. In short, the error dynamics are
	$\dot\phi=\dot z-\tau\dot w=-kL_e\phi$, where the path parameter does not
	appear; then, $\|\phi\|^2$ decays as $\ee^{-2k\lambda_2t}$ because the
	eigenvalues of $L_e$ on $\mathcal{Z}$ are not smaller than $\lambda_2$, and
	Lemma~\ref{lem: pairs} gives ii) and iv).
\end{proof}

Let us discuss Theorem~\ref{thm: main}. Firstly, it solves i) and ii) of
Problem~\ref{prob} for a given path, with
$\beta_{ij}(t)=c^*_{ij}-\sqrt{r_{ij}}\,\phi_0\,\ee^{-k\lambda_2t}$ for any
$\phi_0\geq\|\phi(0)\|$, which is positive for all the pairs if
$\phi_0<\Delta^*$; and with a positive nominal rate, according to v), the
maneuver ends with the classical law around the desired shape. Robots that are
discs of radius $R$ do not collide while
$\beta_{ij}(t)>2R$. Secondly, the price of not sensing a pair of robots is the
factor $\sqrt{r_{ij}}$; e.g., for the path graph 1--2--3 we have that
$r_{12}=r_{23}=1$ for the neighbors, whereas $r_{13}=2$. Thirdly, for the
constant path, Theorem~\ref{thm: main} states that the classical law is only
guaranteed to avoid collisions when the robots start closer to the desired
shape than $\Delta(z_f)$. A reference path removes such a restriction, since it
can start at the initial condition. Finally, the statements i) to iv) hold
whatever the law of the path parameter is, i.e., the geometric task of
converging to the path with a bound for every pair is decoupled from the task
of traveling along the path; in fact, the error obeys the dynamics of the
classical law around a fixed shape. This decoupling is what lets us design the
evolution of the path parameter in Section~\ref{sec: prog}. Note that
Theorem~\ref{thm: main} also holds for $k_w=0$, i.e., pure trajectory tracking
of a time-varying formation without the reaction. The
reaction is meant for robots that do not execute their control actions exactly,
e.g., a team that is stopped, robots that are slower than commanded or
saturated, and unicycles that do not point along their field.

\begin{remark}
	\label{rem: rooted}
	The dynamics (\ref{eq: zdot}) and Theorem~\ref{thm: main} only use that the
	feedforward satisfies $B^{\top}f=\tau$. Any two solutions of this equation
	differ by a common velocity $v(w)\mathbf{1}_N$, which the relative
	coordinates do not see; hence, for the same nominal rate, every solution
	gives the same relative positions and the same path parameter, and the
	choice of $f$ only moves the centroid. For example, let us take a spanning
	tree rooted at a robot $r$, and let $f^r(w)\in\mathbb{C}^N$ have $f^r_r=0$
	and $f^r_i(w)$ equal to the sum of the tangents of the edges along the branch
	of the tree from $r$ to $i$, with the signs of the incidence matrix. Then,
	$f^r$ is another solution of $B^{\top}f^r=\tau$, which differs from
	(\ref{eq: f}) by a common velocity, and robot $i$ only needs the references
	of the edges of that branch, instead of the references of all the edges.
	The price is that the centroid moves during the transient and that the
	robots are faster in general, since (\ref{eq: f}) is the feedforward with
	the least norm; this is why we use (\ref{eq: f}) in the rest of the paper.
\end{remark}

\subsection{The classical law is a particular case}
The control actions (\ref{eq: u}) are the classical law for the constant
reference path. In fact, the classical law is a particular case of (\ref{eq:
u}) in a richer sense: it drives the relative positions along the curve
(\ref{eq: zmodes}), which nobody has designed. Let us look at such a curve as
a reference path.
\begin{proposition}
	\label{pro: classical}
	Let $z_0\in\mathcal{Z}$, $0<\kappa\leq k\lambda_2/2$, $c=1$, $k_w=0$, and
	$\nu(w)=\kappa\max\{1-w,0\}$. The map $z^*:\mathbb{R}\to\mathcal{Z}$ with
	$z^*(w)=z_f$ for $w\geq1$ and
	\begin{equation}
		z^*(w) = z_f + \ee^{-kL_e\,t(w)}(z_0-z_f), \quad t(w) :=
		-\tfrac{1}{\kappa}\ln(1-w),
		\label{eq: clpath}
	\end{equation}
	for $w<1$, is a reference path as in Definition~\ref{def: path}, and for this
	path the control actions (\ref{eq: u}) are the classical law (\ref{eq: ucl})
	for all $z\in\mathcal{Z}$ and all $w\in\mathbb{R}$. Conversely, for this
	nominal rate, $c=1$ and $k_w=0$, if the control actions (\ref{eq: u}) do not
	depend on $w$ for a reference path, then the path is (\ref{eq: clpath}) with
	$z_0=z^*(0)$.
\end{proposition}
\begin{proof}
	See Appendix~\ref{app: classical}.
\end{proof}

Proposition~\ref{pro: classical} places the classical law within our
formulation, and it has three consequences. Firstly, under the classical law
the robots do follow a reference path. Indeed, we can choose $z_0=z(0)$ so
that $\phi(0)=0$, and then the robots stay on (\ref{eq: clpath}) according to
iii) of Theorem~\ref{thm: main}, where $w(t)=1-\ee^{-\kappa t}$ gives back
(\ref{eq: zmodes}). Secondly, nobody designs this path: it is imposed by the
initial condition, the desired shape and the graph, and so are its clearances
and its tolerance. Thirdly, the paths (\ref{eq: clpath}) are, up to their
parametrization, the only reference paths for which the robots do not need the
path parameter, with the
constant path as the member $z_0=z_f$ of the family. Note that the particular
case has $k_w=0$, i.e., the classical law travels its path in open loop, with
the rates of (\ref{eq: zmodes}); with $k_w>0$, a team that starts on the path
(\ref{eq: clpath}) still travels along (\ref{eq: clpath}) as the classical law
does, but the team reacts differently when a disturbance takes the team out of
(\ref{eq: clpath}). In other words, sharing $w$ is
the price to pay for choosing the transient, and what the team gets in return
is the subject of the next section.

\section{The evolution of the path parameter is a design input}
\label{sec: prog}
According to Theorem~\ref{thm: main}, the error and the distances between the
robots are bounded independently of how the path parameter evolves.
Therefore, the nominal rate $\nu$, the command $c$ and the gain $k_w$ are free
to shape how the team travels along the path. Let us exploit this freedom.

\subsection{Speed profiles}
\label{sec: speed}
Let $F(w):=\max_{i\in\mathcal{V}}|f_i(w)|$ be the speed of the fastest robot
per unit of $w$, and let $v_{\text{ref}}(w)>0$ be a Lipschitz function, namely,
the \emph{commanded speed}. We choose the nominal rate
\begin{equation}
	\nu(w) := \min\left\{\nu_{\max}, \, \frac{v_{\text{ref}}(w)}{F(w)}\right\},
	\label{eq: nuspeed}
\end{equation}
where $\nu_{\max}>0$ caps the nominal rate where the path is almost at rest,
e.g., at its ends.
\begin{proposition}
	\label{pro: speed}
	Consider the conditions of Theorem~\ref{thm: main} with a transition as the
	reference path and the nominal rate (\ref{eq: nuspeed}). Then, $\nu$
	satisfies the conditions of v) in Theorem~\ref{thm: main} with
	$\nu_{\min}=\min\{\nu_{\max},\min_{w\in[0,1]}v_{\text{ref}}(w)/
	\max_{w\in[0,1]}F(w)\}$, and for every command $c$ the control actions
	satisfy, for all $t\geq0$,
	\begin{equation}
		\begin{split}
			|u_i(t)| \leq{}& \max_{w\in[0,1]}v_{\text{ref}}(w)\\
			&+ \Big(\frac{k_w}{\sqrt{\lambda_2}}+k\sqrt{|\mathcal{N}_i|}\Big)\,
			\|\phi(0)\|\,\ee^{-k\lambda_2t}.
		\end{split}
		\label{eq: ubound}
	\end{equation}
	Moreover, if $c=1$ and $\phi(0)=0$, then the fastest robot travels at the
	commanded speed $v_{\text{ref}}(w)$ wherever $F(w)\geq
	v_{\text{ref}}(w)/\nu_{\max}$, and slower elsewhere, and the team reaches
	the end of the path at $t=\int_0^1\frac{\mathrm{d}w}{\nu(w)}$.
\end{proposition}
\begin{proof}
	For a transition, $\tau$, and hence $f$ and $F$, vanish outside $[0,1]$,
	where $\nu=\nu_{\max}$; on $[0,1]$, $F$ is Lipschitz and bounded and
	$v_{\text{ref}}$ is positive, which gives $\nu_{\min}$, and $\nu$ is
	globally Lipschitz since $v_{\text{ref}}/F$ only matters where
	$F\geq v_{\text{ref}}/\nu_{\max}>0$. Regarding (\ref{eq: ubound}), we
	have that $u_i=c\,\nu f_i+k_wg\langle\tau,\phi\rangle f_i-k(B\phi)_i$, where
	$|c\,\nu f_i|\leq\nu F\leq v_{\text{ref}}$ since $|c|\leq1$,
	$g\,|\langle\tau,\phi\rangle|\,|f_i|\leq\|\phi\|/\sqrt{\lambda_2}$ since
	$|f_i|\leq\|f\|\leq\|\tau\|/\sqrt{\lambda_2}$ and $g\|\tau\|^2\leq1$, and
	$|(B\phi)_i|\leq\sqrt{|\mathcal{N}_i|}\,\|\phi\|$ by the Cauchy--Schwarz
	inequality; then, i) of Theorem~\ref{thm: main} gives (\ref{eq: ubound}).
	Finally, if $c=1$ and $\phi(0)=0$, then iii) of Theorem~\ref{thm: main}
	gives $\dot w=\nu(w)$, i.e., the robots have the velocities $\nu f_i$; we
	have that $\nu F=v_{\text{ref}}$ wherever $F\geq v_{\text{ref}}/\nu_{\max}$
	and $\nu F<v_{\text{ref}}$ elsewhere, and $w$ goes from $0$ to $1$ in
	$\int_0^1\frac{\mathrm{d}w}{\nu(w)}$.
\end{proof}
Proposition~\ref{pro: speed} lets the designer match the commanded speed and
the gains to the actuators before the maneuver; the second term of (\ref{eq:
ubound}) is conservative, and it vanishes with the error. At the ends of a
transition, where $F$ vanishes, the robots start from rest and accelerate until
the fastest one reaches the commanded speed. For example, a piecewise constant
$v_{\text{ref}}$ joined by ramps makes the team cruise fast in the middle of a
maneuver and approach the desired shape slowly.

\subsection{Holding, moving backwards and driving the team}
\label{sec: drive}
The command $c(t)$ scales the nominal rate in (\ref{eq: w}). With $c=0$, the
team holds the shape of the path that it has reached, since $\dot w$ vanishes
with the error and (\ref{eq: u}) is then the classical law for that shape;
with $c=-1$, the team moves backwards along the path; and with $c=1$ it resumes
the maneuver. According to Theorem~\ref{thm: main}, the error keeps converging
to zero and every pair keeps its bound (\ref{eq: bound}) for any command.
Moreover, let $v_c(t)\in\mathbb{C}$ be a piecewise continuous velocity known to
all the robots, and let every robot add it to its control action,
\begin{equation}
	u_i = v_c + \dot w\,f_i(w) - k\sum_{j\in\mathcal{N}_i}
	\left(z_{ij}-z^*_{ij}(w)\right).
	\label{eq: uvc}
\end{equation}
Since $B^{\top}\mathbf{1}_N=0$, the common velocity does not change $z$; hence,
Lemma~\ref{lem: closed} and Theorem~\ref{thm: main} hold as they are, and the
centroid of the team moves with the velocity $v_c$. Therefore, an operator, or
a supervisor that monitors the environment of the team, drives where the team
goes with $v_c$ and how far along the path the team is with $c$, i.e., with two
broadcast signals, without knowing where the robots are. For the same reason,
a disturbance that is common to all the robots, e.g., a wind or a current that
drifts the whole team, changes neither the relative positions nor the path
parameter: the robots travel with the drift while they complete the maneuver as
if nothing happened, whereas for trajectories planned in absolute coordinates
the same drift is a tracking error for every robot.

\subsection{Closed paths}
\label{sec: closed}
The proof of the statements i) to iv) of Theorem~\ref{thm: main} does not use
that the path ends at $z_f$. Let us call a \emph{closed path} a continuously
differentiable map $z^*:\mathbb{R}\to\mathcal{Z}$ with a locally Lipschitz
tangent and $z^*(w+1)=z^*(w)$ for all $w$, with the clearances and the
tolerance (\ref{eq: clearance}), whose infima are now minima over $[0,1]$.
\begin{corollary}
	\label{cor: closed}
	Consider the conditions of Theorem~\ref{thm: main} with a closed path in
	the place of the reference path. Then, the statements i) to iv) of
	Theorem~\ref{thm: main} hold. Moreover, if $c=1$ and
	$\nu(w)\geq\nu_{\min}>0$ for all $w$, then $w(t)\to\infty$, and a team
	that starts on the path travels one period of it in
	$\int_0^1\frac{\mathrm{d}w}{\nu(w)}$.
\end{corollary}
\begin{proof}
	The proof of i) to iv) in Appendix~\ref{app: main} does not use that the
	path ends at $z_f$; hence, it also holds for a closed path.
	Since $|k_wg\langle\tau,\phi\rangle|\leq\frac{k_w}{2}\|\phi(0)\|
	\ee^{-k\lambda_2t}$, we have that $\dot w\geq\nu_{\min}/2$ after a finite
	time, and iii) of Theorem~\ref{thm: main} gives the period.
\end{proof}
For example, a formation that turns indefinitely, that expands and contracts,
or that cycles through several shapes, follows its closed path with the
bounds of Theorem~\ref{thm: main}, at the rate of its path parameter and without
being driven by time; if the robots are stopped or slowed down, the
reference waits or slows down as we see next.

\subsection{The reference waits for the team}
\label{sec: wait}
Let us now analyze a team that is stopped for a while, e.g., by an operator, by
an obstacle or by a failure, i.e., $\dot p=0$ during an interval $[t_1,t_2]$.
During the stop, $z$ is constant, and the reference moves away from the team
until the reaction cancels the nominal rate.
\begin{proposition}
	\label{pro: wait}
	Consider the conditions of Theorem~\ref{thm: main} with $c=1$ and a
	transition as the reference path, and suppose that all the robots are stopped
	during $[t_1,t_2]$, with $w(t_1)=w_1$ and
	$\|\phi(t_1)\|\leq\varepsilon$. Then, $\|\phi(t)\|\leq e^\dagger$ for all
	$t\in[t_1,t_2]$, where the constant $e^\dagger\geq\varepsilon$, given in
	(\ref{eq: edagger}) in Appendix~\ref{app: wait}, depends on the path, the
	nominal rate, $k_w$, $w_1$ and $\varepsilon$, but not on $t_2$.
	Consequently, for all $t\geq t_2$ and every pair $i\neq j$,
	\begin{equation}
		|p_i(t)-p_j(t)| \geq c^*_{ij}-\sqrt{r_{ij}}\,e^\dagger\,
		\ee^{-k\lambda_2(t-t_2)}.
		\label{eq: boundwait}
	\end{equation}
\end{proposition}
\begin{proof}
	See Appendix~\ref{app: wait}.
\end{proof}

Proposition~\ref{pro: wait} states that the reference waits for the team: the
path parameter holds where the reaction to the lag cancels the nominal rate,
and, for a team stopped on the path, the larger $k_w$ is, the closer to the
team the reference holds. The bound $e^\dagger$ does not depend on the duration
of the stop, and it is calculated before the maneuver for every $w_1$;
therefore, if its maximum over $w_1$ is smaller than
the tolerance, then no two robots collide when the team is released, however
long the stop.

A stop of only some robots is different, since only the relative positions
count, and we give no guarantee for this case. If several robots stop, their
relative positions do not change, and the team cannot follow a path that changes
these relative positions; then, the reference moves away from the team, and the
reaction slows the path parameter down, but how far the reference moves depends
on the path and on $k_w$. If only one robot stops, the other robots can still
reach every point of $\mathcal{Z}$ around the stopped robot, since fixing one
robot only fixes a translation that the relative coordinates do not see. Indeed,
the stopped robot only misses its feedforward, which acts on the other robots as
a disturbance proportional to the speed that the path asks of the stopped robot,
and the converging term around a fixed robot still has a positive rate, i.e.,
$k$ times the smallest eigenvalue of the \emph{grounded Laplacian}, which is $L$
without the row and the column of the stopped robot. Hence, for a moderate $k_w$
we expect the team to complete the reconfiguration around the stopped robot,
with the centroid of the team displaced.

\subsection{Robots that do not execute their control actions exactly}
\label{sec: slower}
Let us now consider robots that do not execute their control actions exactly,
\begin{equation}
	\dot p_i = \rho_i(t)\,u_i + e_i(t),
	\label{eq: execution}
\end{equation}
where the \emph{execution factor} $\rho_i(t)\in\mathbb{C}$ and the execution
error $e_i(t)\in\mathbb{C}$ are unknown and piecewise continuous. For example, a
robot whose motors deliver $80\%$ of the commanded speed has $\rho_i=0.8$, a
robot whose speed saturates at $\bar v$ has $\rho_i=\bar v/|u_i|$, and we will
see in Section~\ref{sec: uni} that a unicycle that does not point exactly along
its field has a complex $\rho_i$. Note that $\rho_i$ scales and rotates the
control action; we require its real part to be positive, i.e., each robot
moves at an angle smaller than $\pi/2$ from its control action, since, e.g.,
$\rho_i=-1$ or $\rho_i=\iota$ for all the robots already makes the classical
law diverge or oscillate.
\begin{proposition}
	\label{pro: slower}
	Consider the conditions of Theorem~\ref{thm: main} with a transition as the
	reference path, a bounded nominal rate, $k_w>0$, the control actions
	(\ref{eq: uvc}) with a bounded $v_c$, and the robots (\ref{eq: execution}),
	where
	$\real\{\rho_i(t)\}\geq\rho_{\min}>0$, $|\rho_i(t)-\rho_c(t)|\leq\xi$ for
	a real $\rho_c(t)\in[\rho_{\min},1]$, and $|e_i(t)|\leq\varepsilon$ for all
	$i\in\mathcal{V}$ and $t\geq0$. If
	\begin{equation}
		\mu := k\rho_{\min}\lambda_2-\xi\,k_w\sqrt{\lambda_N/\lambda_2} > 0,
		\label{eq: mu}
	\end{equation}
	then $\|\phi(t)\|\leq\max\{\|\phi(0)\|,\bar\phi\}$ for all $t\geq0$ and
	$\limsup_{t\to\infty}\|\phi(t)\|\leq\bar\phi$, where the constant
	$\bar\phi\geq0$ is given in (\ref{eq: phibar}) in
	Appendix~\ref{app: slower}; hence, every pair satisfies
	$|p_i(t)-p_j(t)|\geq c^*_{ij}-\sqrt{r_{ij}}\max\{\|\phi(0)\|,\bar\phi\}$.
	Moreover, $\bar\phi$ increases with $\xi$, $\varepsilon$ and
	$1-\rho_{\min}$, and it vanishes if the robots execute their control
	actions exactly.
\end{proposition}
\begin{proof}
	See Appendix~\ref{app: slower}.
\end{proof}

Let us read Proposition~\ref{pro: slower} for robots that are all slower by
the same unknown factor, which may change with time, e.g., because their
batteries are low: then $\xi=0$, $\varepsilon=0$, and
\begin{equation}
	\bar\phi = \bar\nu_2\sqrt{\frac{1-\rho_{\min}}{4\,k_w\,k\,\rho_{\min}
	\lambda_2}}, \quad \bar\nu_2:=\sup_w\nu(w)\sqrt{1+\|\tau(w)\|^2},
	\label{eq: phibarcommon}
\end{equation}
which decreases as $k_w$ grows. Indeed, the robots fall behind the reference,
the path parameter advances more slowly than commanded, and the lag stays small:
the path parameter adapts to the speed of the team, which the robots do not need
to know. In contrast, the bound for the reference driven by time, i.e.,
(\ref{eq: phibartime}) in Appendix~\ref{app: slower}, grows with the deficit of
speed $1-\rho_{\min}$, and only a larger gain $k$ reduces this bound. Two
remarks are in order. Firstly, the lag that
pushes the robots forward is also what makes the path parameter advance more
slowly; hence, a larger $k_w$ trades a smaller lag for a slower maneuver.
Secondly, the spread $\xi$ among the robots is not absorbed, since the path
parameter acts on all the robots alike, and the reaction amplifies the spread,
i.e., $\mu$ decreases with $k_w$. Therefore, $k_w$ must be moderate with respect
to the rate $k\lambda_2$ of the classical law when the robots are
heterogeneous, in particular in large and sparse teams, whose $\lambda_2$ is
small.

Finally, the proofs of Propositions~\ref{pro: wait} and~\ref{pro: slower} do not
use that the path ends at $z_f$, but only that the path and its tangent are
bounded; hence, both propositions also hold for the closed paths of
Section~\ref{sec: closed}.

\section{Design of the reference path}
\label{sec: path}
In Sections~\ref{sec: field} and~\ref{sec: prog} the reference path was given.
Let us now design it so that its tolerance is larger than the uncertainty on
the initial condition, which completes the solution to Problem~\ref{prob}. We
first prove that the design cannot be avoided; then, we construct paths for a
set of initial conditions on any graph, whose tolerance is the largest that any
path admits.

\subsection{Somebody must choose the side}
Let us ask whether a feedback law of the relative positions alone, as the
classical one, could stabilize the desired shape without collisions from every
collision-free initial condition. The answer is negative.
\begin{proposition}
	\label{pro: obstruction}
	There is no locally Lipschitz vector field on
	$\mathcal{Z}\setminus\mathcal{C}$, i.e., no locally Lipschitz time-invariant
	feedback of the relative positions with a collision-free closed loop, for
	which $z_f$ is asymptotically stable with the region of attraction
	$\mathcal{Z}\setminus\mathcal{C}$.
\end{proposition}
\begin{proof}
	The region of attraction of an asymptotically stable equilibrium is
	contractible, since the flow itself contracts it to the equilibrium
	\cite{sontag1998mathematical,bhat2000topological}. Let us prove that
	$\mathcal{Z}\setminus\mathcal{C}$ is not contractible; any pair of robots
	serves for this purpose, and we take robots 1 and 2. According to
	(\ref{eq: pairs}), $p_1-p_2=a_{12}^{\top}z$, which does not vanish on
	$\mathcal{Z}\setminus\mathcal{C}$; hence, its direction is a continuous map
	from $\mathcal{Z}\setminus\mathcal{C}$ to the unit circle. Consider the
	closed curve in $\mathcal{Z}\setminus\mathcal{C}$ along which robot 1 turns
	once around robot 2, close to it, while the other robots stay still and far
	from both. Along this curve, the direction of $p_1-p_2$ turns once around the
	circle. If $\mathcal{Z}\setminus\mathcal{C}$ were contractible, the curve
	could be shrunk to a point within $\mathcal{Z}\setminus\mathcal{C}$, and
	the image of the curve on the circle would shrink to a point with it, which
	is impossible since the number of turns does not change under a continuous
	deformation.
\end{proof}

Consequently, under a law of this class, the team collides or does not
converge from some collision-free initial conditions, or the desired shape is
not stable; navigation functions have saddles for the same reason
\cite{koditschek1990robot}. In fact, $\mathcal{Z}\setminus\mathcal{C}$ is the
configuration space of $N$ distinct points on the plane up to translations,
and the homotopy classes of its closed curves are the pure braids
\cite{fadell1962configuration}. Two robots that exchange their places pass
each other on one side or on the other, and a law of this class cannot decide
the side for all the initial conditions. The argument extends to a controller
with its own state that starts at a fixed value, as ours, since a contractible
region of attraction would then contract $\mathcal{Z}\setminus\mathcal{C}$
through the projection onto $\mathcal{Z}\setminus\mathcal{C}$, whereas hybrid
feedback can overcome this kind
of obstruction \cite{mayhew2011quaternion}. Note that our controller does not
contradict Proposition~\ref{pro: obstruction}: given a path, the convergence is
global, but the absence of collisions is guaranteed within its tolerance, and
other initial conditions need another path. In other words, the path decides
the side.

\subsection{Initial conditions that are known up to a set}
\label{sec: sets}
A path that starts at the initial condition needs the initial relative
positions, which are hardly known precisely before the maneuver, and measuring
them would require the robots to share all their measurements. Nevertheless, in
many applications the robots do know \emph{reasonably} where they start, e.g.,
a team that is deployed on a line or on a grid with a limited accuracy. Let us
formalize this knowledge.
\begin{assumption}
	\label{as: set}
	(a) The graph $\mathcal{G}$, the reference shape $p^*$ and a nominal initial
	configuration $\bar p$ are generated by rules that are known to all the
	robots, i.e., every robot calculates them from the number of robots $N$. (b)
	The initial relative positions belong to
	$\mathcal{Z}_0:=\{z\in\mathcal{Z}:|z_k-\bar z_k|\leq\delta_k\}$, where $\bar
	z:=B^{\top}\bar p$ and the radii $\delta_k\geq0$ are known.\markend
\end{assumption}

In other words, each robot knows the disc where each of its neighbors starts
with respect to itself, but not where exactly. We stack the radii in $\delta$,
so that $\|z-\bar z\|\leq\|\delta\|$ for all $z\in\mathcal{Z}_0$. Under
Assumption~\ref{as: set}, every robot constructs by itself the same transition
from $\bar z$ to $z_f$; hence, nobody needs to measure the whole $z(0)$ or to
send it.
\begin{corollary}
	\label{cor: set}
	Consider the conditions of Theorem~\ref{thm: main} and Assumption~\ref{as:
	set}, and a transition $z^*$ from $\bar z$ with $\|\delta\|<\Delta^*$. Then,
	for every $z(0)\in\mathcal{Z}_0$, Theorem~\ref{thm: main} holds with the
	bounds $|p_i(t)-p_j(t)|\geq
	c^*_{ij}-\sqrt{r_{ij}}\,\|\delta\|\,\ee^{-k\lambda_2t}>0$, and the robots
	pass each other on the same sides for all the initial conditions in
	$\mathcal{Z}_0$.
\end{corollary}
\begin{proof}
	For every $z(0)\in\mathcal{Z}_0$ we have that $\|\phi(0)\|=\|z(0)-\bar
	z\|\leq\|\delta\|<\Delta^*\leq c^*_{ij}/\sqrt{r_{ij}}$.
\end{proof}
Corollary~\ref{cor: set} solves Problem~\ref{prob} for the set $\mathcal{Z}_0$
with bounds that do not depend on the initial condition. Three remarks are in
order. Firstly, the
tolerance is the quantity to design, i.e., the designer looks for a path from
$\bar z$ to $z_f$ with $\Delta^*>\|\delta\|$. Note that the tolerance of a
path is not larger than the one of its endpoints, i.e.,
$\Delta^*\leq\min\{\Delta(\bar z),\Delta(z_f)\}$. Secondly, the condition
$\|\delta\|<\Delta^*$ cannot be relaxed in terms of $\|\delta\|$ alone. Indeed,
if $\Delta^*=\Delta(\bar z)$, then the point of $\mathcal{C}$ that is closest
to $\bar z$ is at the distance $\Delta^*$, and the discs that reach it have
$\|\delta\|=\Delta^*$. Thirdly, the same reasoning with Proposition~\ref{pro:
wait} gives bounds for all the initial conditions of the set when the team is
stopped.

\subsection{A recipe with the largest tolerance for any graph}
\label{sec: recipe}
Let us now propose a recipe that every robot calculates for any number of
robots and any graph, and whose tolerance reaches the upper bound
$\min\{\Delta(\bar z),\Delta(z_f)\}$. Let $\bar p$ and $p^*$ have zero
centroid, and let $\bar d_{ij}:=\bar p_i-\bar p_j$ and
$d^*_{ij}:=p^*_i-p^*_j$. The team first expands by a factor $\gamma\geq1$,
then it turns by an angle $\vartheta$ while it morphs along straight lines
towards the reference shape, and finally it contracts. Each of these steps is
parametrized by the smooth step
\begin{equation}
	h(x) := 10x^3-15x^4+6x^5 \;\; \text{for } x\in[0,1],
	\label{eq: step}
\end{equation}
$h(x)=0$ for $x<0$ and $h(x)=1$ for $x>1$. The step (\ref{eq: step}) is the
polynomial of least degree that goes from $0$ to $1$ with vanishing first and
second derivatives at $x\in\{0,1\}$, i.e., six conditions, which need the
degree five. Hence, the team starts and ends each step at rest and without
acceleration, and the path is twice continuously differentiable where the
steps meet. The second derivative matters: the path then causes no jump in the
accelerations of the robots, nor in the rate of the desired heading of the
unicycles in Section~\ref{sec: uni}, whereas a cubic step, whose second
derivative jumps at its ends, would. With $h_n:=h(3w-n+1)$, $n\in\{1,2,3\}$,
i.e., one step per third of $[0,1]$,
we write the recipe as the curve of configurations
\begin{equation}
	\begin{aligned}
		p(w) &= \zeta(w)\,\ee^{\iota\vartheta h_2}\Big((1-h_2)\,\bar p+
		h_2\,\ee^{-\iota\vartheta}p^*\Big),\\
		\zeta(w) &:= 1+(\gamma-1)(h_1-h_3).
	\end{aligned}
	\label{eq: recipe}
\end{equation}
\begin{proposition}
	\label{pro: recipe}
	Consider two configurations $\bar p$ and $p^*$ without coincident robots,
	$\vartheta\in\mathbb{R}$ and $\gamma\geq1$. Then, $z^*(w)=B^{\top}p(w)$ with
	(\ref{eq: recipe}) is a transition from $\bar z$ to $z_f$ with the clearances
	\begin{equation}
		c^*_{ij}=\min\{|\bar d_{ij}|,\,\gamma\,m_{ij}(\vartheta),\,|d^*_{ij}|\},
		\label{eq: crecipe}
	\end{equation}
	where $m_{ij}(\vartheta):=\min_{y\in[0,1]}|(1-y)\bar
	d_{ij}+y\,\ee^{-\iota\vartheta}d^*_{ij}|$ vanishes only if $\vartheta=\arg
	d^*_{ij}-\arg\bar d_{ij}+\pi$ modulo $2\pi$. Hence, for all the angles
	$\vartheta$ but $N(N-1)/2$ at most,
	$m(\vartheta):=\min_{i<j}m_{ij}(\vartheta)/\sqrt{r_{ij}}$ is positive, the
	tolerance of the path is $\Delta^*=\min\{\Delta(\bar
	z),\Delta(z_f),\gamma\,m(\vartheta)\}$, and it is the largest possible for
	$\gamma\geq\min\{\Delta(\bar z),\Delta(z_f)\}/m(\vartheta)$.
\end{proposition}
\begin{proof}
	See Appendix~\ref{app: recipe}.
\end{proof}
Proposition~\ref{pro: recipe} completes Corollary~\ref{cor: set}: any two
configurations without coincident robots are joined by a transition with the
tolerance of its endpoints, i.e., the set of initial conditions that the path
serves is the largest ball around $\bar z$ that any path admits, at the price
of expanding the formation. The recipe only has two scalars, which every robot
calculates from the rules and the radii of Assumption~\ref{as: set}: the angle
$\vartheta^*$ that maximizes $m(\vartheta)$ on a fixed grid, where each
$m_{ij}(\vartheta)$ is the distance from the origin to a segment, and the
smallest expansion $\gamma\geq1$ such that
$\|\delta\|\leq0.9\,\gamma\,m(\vartheta^*)$, which admits the set if
$\|\delta\|<\min\{\Delta(\bar z),\Delta(z_f)\}$. This $\gamma$ expands the
formation no more than the set needs, whereas the $\gamma$ of
Proposition~\ref{pro: recipe} gives the largest tolerance. If the turn alone
admits
the set, then $\gamma=1$, the first and the third steps do nothing, and we drop
them, i.e., $h_2=h(w)$. We remark that the recipe is not optimal, e.g., the
robots travel further than needed, and that the expansion may be large when
the reference shape scrambles the relative positions. For the reversal of a
line we have that $d^*_{ij}=-\bar d_{ij}$; thus, $\vartheta=\pi$ and
$\gamma=1$ give a rigid half turn of the line.

\section{Unicycles}
\label{sec: uni}
Let us now consider robots with the unicycle dynamics
\begin{equation}
	\dot x_i = v_i\,\ee^{\iota\theta_i}, \quad \dot\theta_i = \omega_i, \quad
	\forall i\in\mathcal{V},
	\label{eq: uni}
\end{equation}
where $x_i\in\mathbb{C}$ is the center of the axle of robot $i$,
$\theta_i\in\mathbb{R}$ is its heading with respect to the common orientation,
and the linear and angular speeds $v_i,\omega_i\in\mathbb{R}$ are its
commands. As in guiding vector fields for a single robot
\cite{kapitanyuk2018guiding,yao2021singularity}, we control the center of the
robot by aligning its heading with the field. That is, from now on
$z=B^{\top}x$ stacks the relative positions between the centers, $u_i$ is
(\ref{eq: uvc}) evaluated with these relative positions,
$\theta_{d,i}:=\arg u_i$ is the \emph{desired heading}, and
\begin{align}
	\omega_i &= \dot\theta_{d,i}-k_\theta\,\psi_i, \quad
	\psi_i := \angle\,\ee^{\iota(\theta_i-\theta_{d,i})}\in[-\pi,\pi),
	\label{eq: omega}\\
	v_i &= \max\big\{0,\,\langle\ee^{\iota\theta_i},u_i\rangle\big\},
	\label{eq: v}
\end{align}
where $k_\theta>0$, $\psi_i$ is the \emph{heading error}, and
$\dot\theta_{d,i}$ is the rate of the desired heading. In words, the robot
turns towards its field and moves forward with the component of the field
along its heading; it never moves backwards, and it turns in place when it
points away from its field. Note that $v_i$ is not a reference that the robot
must track: the robot needs neither its own speed nor a model of its motors.
What the motors deliver enters, as we see next, as an execution factor.
\begin{proposition}
	\label{pro: uni}
	Consider $N$ unicycles (\ref{eq: uni}) whose motors deliver $\sigma_iv_i$
	and $\sigma_i\omega_i$ for the commands (\ref{eq: omega})--(\ref{eq: v}),
	where the unknown factors $\sigma_i(t)\in[\sigma_{\min},1]$ are piecewise
	continuous and $\sigma_{\min}>0$. Then:
	\begin{enumerate}
		\item[i)] $\dot x_i=\rho_iu_i$ with $\rho_i=\sigma_i\cos\psi_i\,
		\ee^{\iota\psi_i}$ while $|\psi_i|\leq\pi/2$, and $\dot x_i=0$ otherwise.
		\item[ii)] If $|\psi_i(t)|\leq\bar\psi<\pi/2$ for all $i\in\mathcal{V}$ and
		$t\geq t_0$, then Proposition~\ref{pro: slower} holds from $t_0$ with
		$\rho_{\min}=\sigma_{\min}\cos^2\bar\psi$, $\varepsilon=0$, and
		$\xi=\sin\bar\psi+\sup_{i,t}|\sigma_i(t)-\sigma_c(t)|$ for any common
		factor $\sigma_c(t)\in[\sigma_{\min},1]$.
		\item[iii)] While $u_i\neq0$ and the turn rate does not saturate, the
		heading error obeys $\dot\psi_i=
		-\sigma_ik_\theta\psi_i-(1-\sigma_i)\dot\theta_{d,i}$; in particular, it
		decays exponentially at the rate $k_\theta$ if $\sigma_i=1$.
	\end{enumerate}
\end{proposition}
\begin{proof}
	For i), $\ee^{\iota\theta_i}=\ee^{\iota\psi_i}u_i/|u_i|$, so
	$\langle\ee^{\iota\theta_i},u_i\rangle=|u_i|\cos\psi_i$, which is not negative
	while $|\psi_i|\leq\pi/2$, and $\dot x_i=\sigma_i|u_i|\cos\psi_i\,
	\ee^{\iota\psi_i}u_i/|u_i|$. For ii), $\real\{\rho_i\}=\sigma_i\cos^2\psi_i
	\geq\rho_{\min}$, and $|\rho_i-\sigma_c|\leq\sigma_i|\cos\psi_i\,
	\ee^{\iota\psi_i}-1|+|\sigma_i-\sigma_c|$, where $|\cos\psi\,\ee^{\iota\psi}-1|
	=|\sin\psi|$. For iii), $\dot\psi_i=\sigma_i\omega_i-\dot\theta_{d,i}$ with
	(\ref{eq: omega}).
\end{proof}

Proposition~\ref{pro: uni} reduces unicycles to robots that execute their
field with an execution factor. The cosine of the heading error and the factors
of the motors slow a robot down, and the path parameter adapts to the part that
is common to the team; the sine of the heading error and the spread of the
factors deviate the robot from its field, and the converging term absorbs these
deviations as long as $\mu>0$ in
(\ref{eq: mu}). Note that $\xi$ contains $\sin\bar\psi$, i.e., the
condition $\mu>0$ requires the headings to be aligned, which iii) provides
after a transient. While a robot points away from its field, e.g., at the
start, it turns in place, which for that robot is a stop. The conditions in ii)
of Proposition~\ref{pro: uni} are conservative, and we evaluate the
distances in simulations.

Let us comment on the implementation. Firstly, the center is the controlled
point, i.e., $z$ stacks the relative positions between the centers. If the
sensors are not mounted at the centers, then their offsets are corrected with
the headings of the robots, as we do in Section~\ref{sec: exp}. The headings
with respect to the common orientation are needed to express the measurements
and to steer. Secondly,
$\dot\theta_{d,i}$ is the derivative of $\arg u_i$, which involves the
velocities of the neighbors; on a digital controller it is the difference of
$\theta_{d,i}$ between two samples divided by the period, which is what we
simulate. Thirdly, for a differential-drive robot the commands are converted
into the speeds of its two sides, $v_i\pm\omega_id_b/2$, where $d_b$ is the
distance between the centers of the two sides; when the speed of one side
saturates, we keep the turn rate and reduce the linear speed, which is
one more execution factor. Finally, we limit the turn rate to
$|\omega_i|\leq\bar\omega$ and, where the field is weak, i.e., $|u_i|<u_t$, to
$\bar\omega|u_i|/u_t$, so that a robot
does not spin in place where it barely has to move. We do not stop the robots
below a threshold of the field: we found in simulations that the reference
then waits for robots that do not move, and the team stalls.

\section{Simulations and experiment}
\label{sec: sim}
In this section, we test the controller (\ref{eq: u})--(\ref{eq: w})
with the unicycle commands (\ref{eq: omega})--(\ref{eq: v}) in simulations
of differential-drive robots whose dimensions and speeds are those of the
small robots of our experiment. We first describe the robots and how the
controller runs on them. Then, we simulate a team of $100$ robots, and we
compare our controller with the classical law (\ref{eq: ucl}) and with the
path parameter driven by time, also when some robots freeze. Finally, we
present an experiment with four robots.

\subsection{The robots}
\label{sec: robots}
The robots of the simulations are modeled after the Pololu Zumo 2040, a
differential-drive robot of $96\times99\times39$\,mm that weighs
$160$\,g without batteries. Instead of a wheel, each of its two sides has
a rubber belt driven by its own motor; the belts are $15$\,mm wide, and
we take $d_b=83$\,mm for the distance between their centers. We limit the speeds
of the two sides,
$v_i\pm\omega_id_b/2$, to $0.3$\,m/s, and the turn rate to
$|\omega_i|\leq\bar\omega=3$\,rad/s, below the $7.2$\,rad/s that the two
sides would give without slip. We model each robot as a disc of radius
$R=75$\,mm centered at $x_i$, the middle point between its belts, which
covers its body; hence, robots $i$ and $j$ touch when
$|x_i-x_j|<2R=0.15$\,m.

The controller is the one of Section~\ref{sec: uni}. Each robot $i$
calculates the control action $u_i$ in (\ref{eq: u}) from the relative
positions $z_{ij}$ of its neighbors, $w$ and $\dot w$, and it follows $u_i$
with the commands (\ref{eq: omega})--(\ref{eq: v}), i.e., the robot aligns
its heading $\theta_i$ with $u_i$. The controller runs on board every
$50$\,ms, i.e., at $20$\,Hz, with $k=1.5$\,s$^{-1}$ in (\ref{eq: u}) and
$k_\theta=4$\,s$^{-1}$ in (\ref{eq: omega}), and with the turn rate capped
by $\bar\omega|u_i|/u_t$ where $|u_i|<u_t=0.05$\,m/s, as described at the
end of Section~\ref{sec: uni}; we use these values throughout this section.
One robot, which we call the \emph{root}, integrates the path parameter with
(\ref{eq: w}), where $c=1$, and broadcasts $w$ and $\dot w$ to the other
robots. In return, the robot at the tail of each edge $\mathcal{E}_k$ sends
$\langle\tau_k(w),\phi_k\rangle$ to the root, since (\ref{eq: w}) needs the
sum of these products over the edges.

\subsection{A large number of robots}
\label{sec: many}
Let us consider a team of $N=100$ robots. With this team, we illustrate what the
classical law (\ref{eq: ucl}) does not give: the lower bound of
Corollary~\ref{cor: set} on the distance of every pair of robots, also of the
pairs that do not sense each other, which is known before the maneuver.

In the simulations, the drives of the robots are not ideal. A side of a
robot does not move when its commanded speed is below $2$\,cm/s. The motors
of robot $i$ deliver the fraction $\sigma_i$ of the commanded speeds of its
two sides, and the belts slip in turns, so that the robot turns at the
fraction $\chi_i$ of the rate that the speeds of its two sides would give. The
factors $\sigma_i\in[0.8,1]$ and $\chi_i\in[0.7,0.9]$ are constant, drawn
uniformly for each robot, and unknown to the robots. The factor $\sigma_i$
is the one of Proposition~\ref{pro: uni}, whereas the slip $\chi_i$ slows the
turns down, which Proposition~\ref{pro: uni} does not consider. The
robots receive $w$ and $\dot w$ one period, i.e., $50$\,ms, after the root
broadcasts them, and they measure the relative positions $z_{ij}$ of their
neighbors without noise. Two robots $i$ and $j$ crash when they touch,
i.e., when $|x_i-x_j|<0.15$\,m: both robots stay where they are for the
rest of the run, the other robots keep measuring them, and a robot that
runs into a crashed robot crashes as well.

The nominal initial configuration $\bar p$ of Assumption~\ref{as: set} is
the sunflower pattern $\bar p_i=a\sqrt{i-1/2}\,\ee^{\iota i\pi(3-\sqrt{5})}$,
i.e., each robot is turned by the golden angle $\pi(3-\sqrt{5})$ with respect to
the previous one, which spreads the robots evenly on a
disc centered at the origin. Robot $i\geq3$ senses the two robots of
$\{1,\dots,i-1\}$ that are nearest to $\bar p_i$, and robot 2 senses robot
1, i.e., a graph that grows as the team is deployed. For $a=1$\,m, the disc
has a radius of $10$\,m, and only $197$ of the $4950$ pairs are sensed,
with $\lambda_2=0.12$. The root is robot 1. Each robot $i$ starts within
$1.5$\,cm of $\bar p_i$ with an arbitrary heading $\theta_i(0)$; hence, the
radii of Assumption~\ref{as: set} are $\delta_k=3$\,cm, and
$\|\delta\|=0.42$\,m. The reference shape $p^*$ is the ring of radius
$15$\,m where the robots are evenly spaced, in the order of the angles of
$\bar p_i$.

The classical law (\ref{eq: ucl}) only needs the reference shape $p^*$.
The other two controllers that we simulate, i.e., ours and the one with the
path parameter driven by time, also known as trajectory tracking, follow
the same reference path $z^*(w)=B^{\top}p(w)$, where $p(w)$ is the recipe
(\ref{eq: recipe}). Each robot calculates the two scalars of the recipe
from $N$ and the radii $\delta_k$, as described in
Section~\ref{sec: recipe}: $\vartheta^*=165.5^\circ$, on a grid of step
$0.5^\circ$, and $\gamma=1$, i.e.,
the turn alone reaches the tolerance of the endpoints,
$\Delta^*=\Delta(z_f)=0.82$\,m, with $\Delta(\bar z)=1.90$\,m. Both
controllers use the nominal rate (\ref{eq: nuspeed}) with
$\nu_{\max}=0.05$\,s$^{-1}$ and with the commanded speed
$v_{\text{ref}}(w)=0.2$\,m/s for $w\leq0.2$ and for $w\geq0.8$,
$v_{\text{ref}}(w)=0.3$\,m/s for $0.3\leq w\leq0.7$, and linear in between;
with the nominal rate alone, $w$ reaches $1$ in $145$\,s. Our controller
uses $k_w=1$\,s$^{-1}$ in (\ref{eq: w}). Since $\|\delta\|<\Delta^*$,
Corollary~\ref{cor: set} guarantees, for points that execute (\ref{eq: u})
exactly, that robots $i$ and $j$ stay at least
$c^*_{ij}-\sqrt{r_{ij}}\|\delta\|$ apart. The smallest of these lower
bounds over the $4950$ pairs is $0.44$\,m, more than the $0.15$\,m at which
two robots crash.

\begin{figure*}[t]
	\centering
	\subfloat[Classical law (\ref{eq: ucl}). The robots run through the center of
	the team, and
	$80$ of them crash (red: the robots that have crashed),
	among them robots $4$ and $81$ (red circle, where
	the two robots crash). The last three snapshots are closer
	views.]{\includegraphics{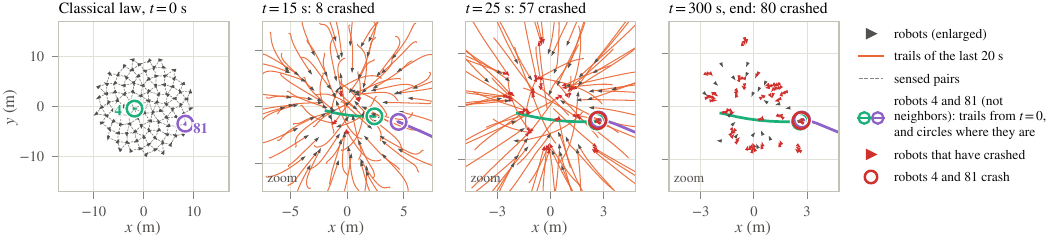}}\\[2pt]
	\subfloat[The path parameter driven by time, i.e., $k_w=0$ in
	(\ref{eq: w}), which is trajectory tracking; no robot is disturbed. The
	reference $z^*(w(t))$ does not wait for the robots, whose motors deliver
	less than commanded: robots $39$ and
	$94$ are the first ones to crash (red circle), and
	$32$ robots have crashed by the end,
	$t=300$\,s.]{\includegraphics{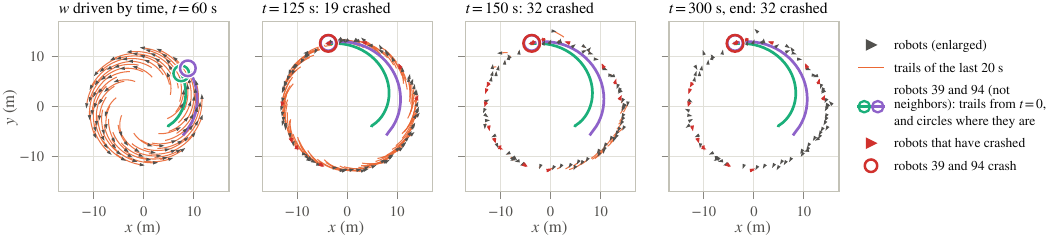}}\\[2pt]
	\subfloat[The path parameter driven by time, with the nominal rate
	(\ref{eq: nuspeed}) multiplied by $0.7$, and $10$ robots
	that freeze one after another (squares: the robots that are frozen at the
	instant of the snapshot). The reference $z^*(w(t))$ does not wait: robot
	$49$ runs into robot $70$, which has
	been frozen (red circle, where the two robots crash), and $39$
	robots have crashed by the
	end.]{\includegraphics{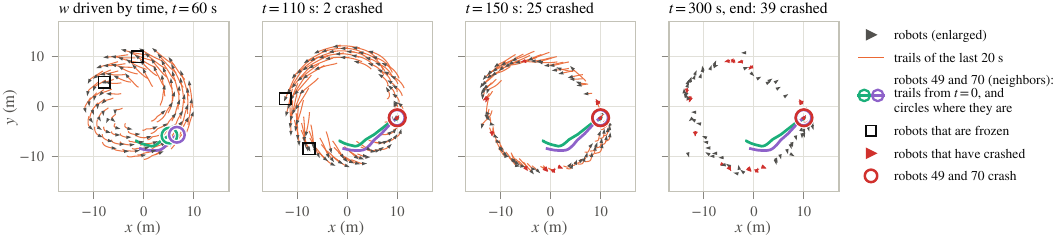}}
	\caption{The baselines. $N=100$ robots deployed on the sunflower pattern
	$\bar p$ must form the ring $p^*$. Every run of Figs.~\ref{fig: base}
	to~\ref{fig: ringdist} starts from the same initial condition, with the same
	factors $\sigma_i$ and $\chi_i$. The initial condition is the one with the most
	crashed robots under the classical law (\ref{eq: ucl})
	among those that we tried. In each part, snapshots of the positions with the
	trails of the last 20\,s, i.e., where each robot has been, and the whole
	trails of two robots, whose positions at each snapshot are encircled in the
	colors of their trails; the robots are drawn larger than they are, and the
	sensed pairs only at $t=0$.}
	\label{fig: base}
\end{figure*}

\begin{figure*}[t]
	\centering
	\subfloat[No robot is disturbed, and the nominal rate
	(\ref{eq: nuspeed}) is the one of Fig.~\ref{fig: base}(b), i.e., not
	multiplied by $0.7$. Robots
	$4$ and $81$, which are $6$ edges apart
	in the graph and crash in Fig.~\ref{fig: base}(a), never come closer than
	$10.58$\,m.]{\includegraphics{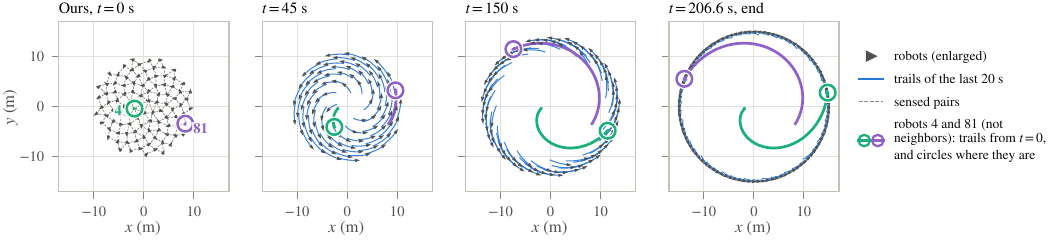}}\\[2pt]
	\subfloat[The robots of Fig.~\ref{fig: base}(c) freeze at the same
	instants, and the nominal rate (\ref{eq: nuspeed}) is the one of (a). No robots
	crash, and robots $49$ and $70$, which crash in
	Fig.~\ref{fig: base}(c), never come closer than
	$0.91$\,m.]{\includegraphics{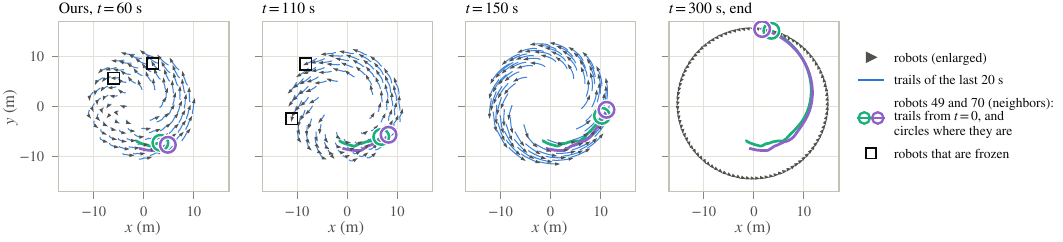}}
	\caption{Our controller, i.e., (\ref{eq: u})--(\ref{eq: w}) with
	$k_w=1$\,s$^{-1}$, in the scenarios of Fig.~\ref{fig: base}, drawn as in
	Fig.~\ref{fig: base}.}
	\label{fig: ring}
\end{figure*}

\begin{figure*}[t]
	\centering
	\includegraphics{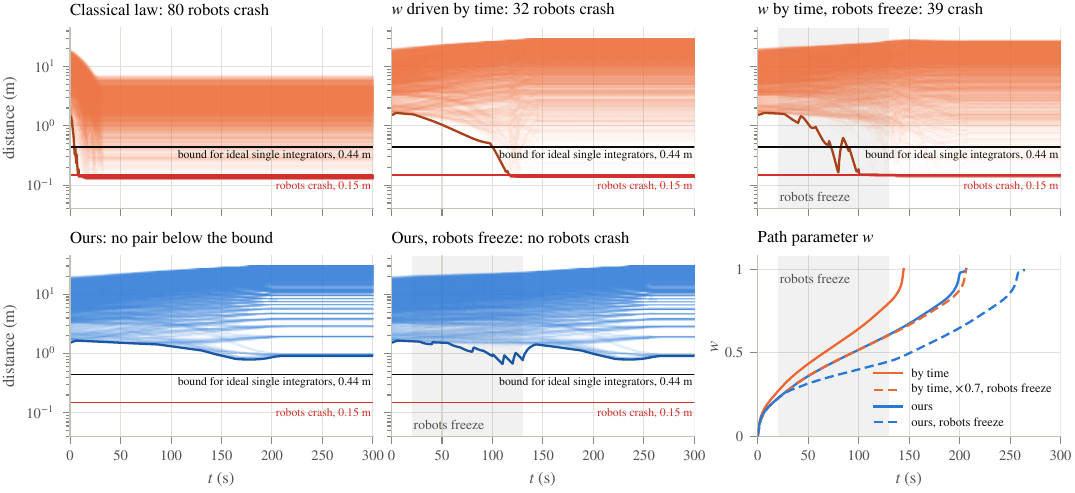}
	\caption{Distance between the centers of every pair of robots in the
	three runs of Fig.~\ref{fig: base} (top) and in the two runs of
	Fig.~\ref{fig: ring} (bottom left and center), i.e., $4950$ thin lines each,
	and of the
	closest pair at each instant (thick line). The black line is the smallest
	of the lower bounds $c^*_{ij}-\sqrt{r_{ij}}\|\delta\|$ of
	Corollary~\ref{cor: set} for ideal single-integrator points, i.e., points
	that execute (\ref{eq: u}) exactly, $0.44$\,m, and the red line
	the distance at which two robots crash, $0.15$\,m; in red, the pairs while they
	are closer than $0.15$\,m. The shaded
	interval is the time during which robots freeze. At the bottom right, the path
	parameter $w$, until $w=1$, of the four runs that follow the reference path
	$z^*(w)$: driven by time in Fig.~\ref{fig: base}(b) and, with the nominal rate
	(\ref{eq: nuspeed}) multiplied by $0.7$, in Fig.~\ref{fig: base}(c); and
	with our controller in Fig.~\ref{fig: ring}(a) and in Fig.~\ref{fig: ring}(b),
	where $w$ slows down to wait for the robots: hence the gaps between the two
	solid lines and between the two dashed lines.}
	\label{fig: ringdist}
\end{figure*}

\emph{The baselines.} We first consider two controllers whose reference is
in open loop, i.e., the classical law and a time-varying formation, also known
as the trajectory tracking law.
All the runs start from the same initial condition and last $300$\,s.
Fig.~\ref{fig: base}(a) depicts the classical law (\ref{eq: ucl}). The
robots run through the center of the team, and the first two robots crash
at $t=8$\,s; in Fig.~\ref{fig: ringdist}, the distances of the
pairs that crash fall to the red line, i.e., to $0.15$\,m, and stay there.
In the end, $80$ of the $100$ robots crash,
$29$ of them into a robot that had already crashed, and the
team never forms the ring $p^*$. Of the $55$ pairs that crash,
only $16$ sense each other, i.e., most collisions are between
robots that do not measure each other.

Fig.~\ref{fig: base}(b) depicts the path parameter driven by time, i.e.,
$k_w=0$ in (\ref{eq: w}) as in Remark~\ref{rem: cases}, with the control
action (\ref{eq: u}), the reference path $z^*(w)$ and the nominal rate
(\ref{eq: nuspeed}) given above. In other words, the reference
$z^*(w(t))$ is a trajectory that the robots track. Note that no robot is
disturbed. Nevertheless, the motors of robot $i$ deliver the fraction
$\sigma_i$ of the commanded speeds, and the reference does not wait for the
robots: the robots fall behind $z^*(w(t))$, the first two robots crash at
$t=115$\,s, and $32$ of the $100$ robots have crashed
at the end of the run, $4$ of them into a robot that had already
crashed; the other $68$ robots do not form the ring $p^*$.
Therefore, a reference in open loop must be slow enough for the slowest
robot, whose factors $\sigma_i$ and $\chi_i$ the designer does not know.
Indeed, if we multiply the nominal rate (\ref{eq: nuspeed}) by
$0.7$, then $w$ reaches $1$ at $t=206$\,s, i.e., as late as with
our controller in Fig.~\ref{fig: ring}(a), no robots crash, and $\|\phi\|$ stays
below $0.48$\,m.

However, the slower reference does not wait for a robot that fails either.
Let us disturb the team. Robots $10,20,\dots,100$ freeze, i.e., the motors
of each of them are switched off during $20$\,s, one after
another: robot $10$ freezes at $t=20$\,s, robot
$20$ at $t=30$\,s, and so on every
$10$\,s until robot $100$, which moves again at
$t=130$\,s; hence, two robots are frozen at the same time for
$30\leq t<120$\,s. The neighbors of a frozen robot
keep measuring it. Fig.~\ref{fig: base}(c) depicts the path parameter
driven by time, i.e., $k_w=0$, with the nominal rate (\ref{eq: nuspeed})
multiplied by $0.7$. The reference $z^*(w(t))$ does not wait for the
frozen robots, and the other robots follow $z^*(w(t))$: at
$t=100$\,s, robot $49$ runs into robot
$70$, which was frozen for
$80\leq t<100$\,s. Robots $49$ and
$70$ stay where they crash, the reference goes on, and the
collisions spread: at the end of the run, $39$ of the $100$
robots have crashed, $5$ of them into a robot that had
already crashed, and the other $61$ robots do not form the
ring $p^*$.

\emph{Our controller.} Fig.~\ref{fig: ring}(a) depicts the reconfiguration
with our controller, i.e., (\ref{eq: u})--(\ref{eq: w}) with
$k_w=1$\,s$^{-1}$, and with the nominal rate (\ref{eq: nuspeed}) that makes
the robots crash in Fig.~\ref{fig: base}(b). The team turns while it
morphs, as the recipe (\ref{eq: recipe}) prescribes, and every robot
spirals out to its place on the ring $p^*$. Fig.~\ref{fig: ringdist}
depicts the distance of every pair along the same run, and no pair comes
below the bound of $0.44$\,m. Indeed, every pair $(i,j)$ stays above its
own bound $c^*_{ij}-\sqrt{r_{ij}}\|\delta\|$ with a margin of at least
$0.21$\,m, and the closest approach of two robots is
$0.79$\,m. Moreover, the pairs that come closest are pairs
that do not sense each other, whereas the sensed pairs never come closer
than $1.44$\,m; and robots $39$ and $94$,
which are the first ones to crash in Fig.~\ref{fig: base}(b), never come
closer than $0.85$\,m.

We remark that the simulated robots are not points that execute
(\ref{eq: u}) exactly, and Corollary~\ref{cor: set} does not cover them.
Indeed, $\|\phi\|$ grows while the robots turn towards $u_i$ at the start
and, during the reconfiguration, because their motors deliver different
fractions $\sigma_i$ of the commanded speed; $\|\phi\|$ reaches
$0.51$\,m, which is more than $\|\delta\|=0.42$\,m. However,
$\|\phi\|$ stays below the tolerance $\Delta^*=0.82$\,m, and
(\ref{eq: lemma}) in Lemma~\ref{lem: pairs} with
$\|\phi\|=0.51$\,m still keeps every pair at least
$0.35$\,m apart, more than the $0.15$\,m at which two robots crash.
Note also that the robots are not told $\sigma_i$ and $\chi_i$. Instead, the
path parameter waits for the robots: in Fig.~\ref{fig: ringdist} (bottom
right), $w$ reaches $1$ at
$t=206$\,s, whereas the nominal rate (\ref{eq: nuspeed}) alone
takes $w$ to $1$ in $145$\,s.

Fig.~\ref{fig: ring}(b) depicts our controller with the robots of
Fig.~\ref{fig: base}(c) frozen at the same instants, and with the nominal
rate (\ref{eq: nuspeed}), i.e., not multiplied by $0.7$. No robots
crash, and the closest approach of two robots is $0.66$\,m. The
path parameter slows down while robots are frozen, as we can see in
Fig.~\ref{fig: ringdist} (bottom right), and $w$ reaches $1$ at
$t=264$\,s. We remark that Fig.~\ref{fig: ring}(b) is an
illustration and not a guarantee. Indeed, a frozen robot is a stopped robot
in the sense of Section~\ref{sec: wait}, but
Proposition~\ref{pro: wait} requires that all the robots stop: with
$k_w=1$\,s$^{-1}$ the path parameter slows down but does not hold for two
frozen robots out of $100$, and $\|\phi\|$ reaches $2.1$\,m, which
is above the tolerance $\Delta^*=0.82$\,m; hence, (\ref{eq: lemma}) in
Lemma~\ref{lem: pairs} does not keep the robots apart while robots are
frozen.

\subsection{Experiment with four robots}
\label{sec: exp}
\begin{figure*}[t]
	\centering
	\subfloat[Frames of the video at $t=0$, $4$,
	$8$, $12$ and $16$\,s, and at the
	end of the run, $t=21.5$\,s. The colored line behind each
	robot is its trail, i.e., where it has been so far in the image. The
	robots are numbered in the first and in the last frame, and the tiles of
	the floor are squares of side
	$0.3$\,m.]{\includegraphics[width=\textwidth]{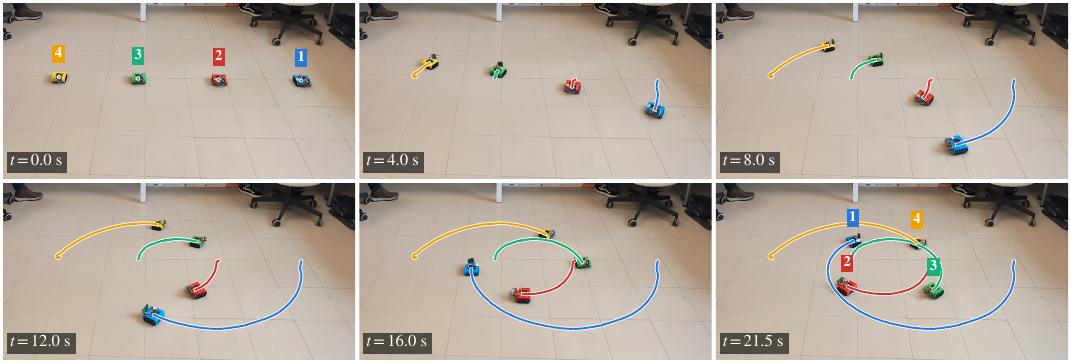}}%
	\\[2pt]
	\subfloat[The same run as the robots estimate it. On the left, the plane
	of the relative positions, each estimate from its start (open circle) to
	its end (filled circle) with its reference path $z^*_{ij}(w)$ (dotted): the
	relative positions of
	the sensed pairs in blue, and the relative positions of the pairs that do
	not sense each other, which we calculate from the sensed ones, in gray.
	The grid is of $0.5$\,m, and the origin is the center of the red disc of
	radius $0.15$\,m: two robots crash when their relative position
	enters the disc.
	On the right, the path parameter $w$ (dashed, with the nominal rate
	(\ref{eq: nuspeed}) alone), the error $\|\phi\|$ that the root
	calculates from the estimates, and the smallest estimated distance among
	the sensed pairs and among the other pairs; the black line is the bound
	(\ref{eq: lemma}) with the largest $\|\phi\|$ of the run,
	$4.0$\,cm, and the red dotted line is the
	distance at which two robots crash,
	$0.15$\,m.]{\includegraphics{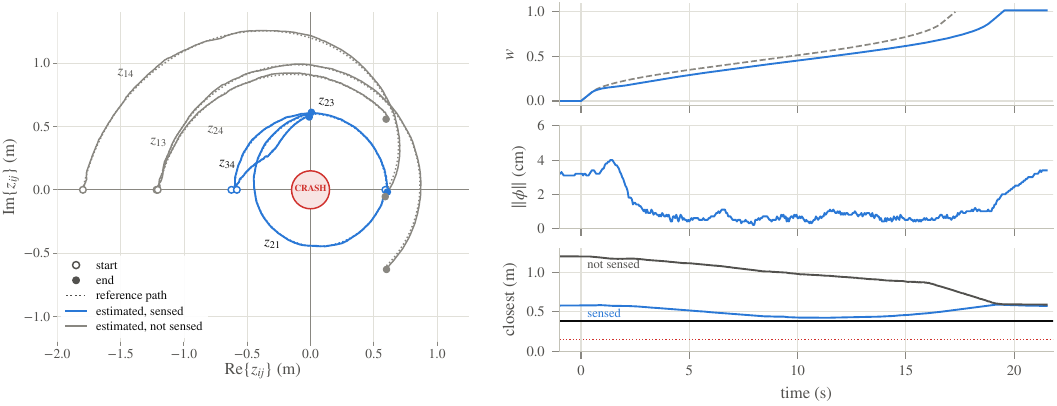}}
	\caption{Experiment with four Zumo 2040 robots that take a line to a
	square while the team makes half a turn. The camera looks at the team
	from the opposite side, i.e., the frames of (a) are turned by half a turn
	with respect to the axes of (b).}
	\label{fig: xp}
\end{figure*}

The experiment is with four Zumo 2040 robots, which sense each other on the
path graph 1--2--3--4 with the edges $\mathcal{E}_1=(2,1)$,
$\mathcal{E}_2=(2,3)$ and $\mathcal{E}_3=(3,4)$, and with robot 2 as the
root. There is no external positioning system, i.e., the controller only
has what the robots estimate and measure on board. The numbers that we
report are these on-board estimates, unless we say that a number is
measured in the video. A camera
records the experiment, and the floor of the laboratory has square tiles of
side $0.3$\,m, which give the scale of the images of the camera.

\emph{The relative positions.} Each robot has encoders at its two motors and
a gyroscope, and it carries a Qorvo DWM1001-DEV ultra-wideband (UWB) board at
its front, whose antenna is $d_a=54$\,mm ahead of the center of the
robot. The boards run AEROSENSE \cite{aerosense}, an anchor-free network for
swarms of robots, which can supply the relative positions of the
robots. Nevertheless, in this paper we only take from the network the
distances between the robots, and we use the network to exchange messages
among the robots. The reason is reproducibility: other groups can repeat the
experiment with radios that measure distances and with the filter that we
describe next. The price is that the initial relative positions $z(0)$
must be known in advance, and that the headings are not corrected.
Odometry corrected with distances is also the strategy of \cite{zhou2022swarm}
for aerial swarms, where the distances
are measured between UWB radios, and where the frames of the robots must
also be consistent at the start.

Each robot $i$ integrates its odometry, i.e., an estimate
$\hat x_i\in\mathbb{C}$ of $x_i$ from its encoders, with $\hat
x_i(0)=\bar p_i$, and an estimate $\hat\theta_i$ of $\theta_i$ from its
gyroscope, where $\hat\theta_i(0)$ is the heading with which we place all
the robots. There is no compass; the bias of each gyroscope is calibrated
while the robot stands before the start. This calibration is enough for an
experiment that lasts less than $25$\,s. The robots
exchange $\hat x_i$ and $\hat\theta_i$ through the network. Then, for
each edge $\mathcal{E}_k=(i,j)$, robot $i$ estimates $z_{ij}$ as
\begin{equation*}
	\hat z_k = \hat x_i-\hat x_j+o_k,
\end{equation*}
and sends $\hat z_k$ to robot $j$, where the offset $o_k$ accounts for the
errors of the placement and of the two odometries; both robots use
$\hat z_k$ in (\ref{eq: u}). An extended Kalman filter estimates
$o_k$ from the distance $\ell_k$ that the network measures between the
antennas of the two robots. Let us write the filter in $\mathbb{R}^2$, and
let $\Pi_k\in\mathbb{R}^{2\times2}$ be the covariance of $o_k$, with
$o_k(0)=0$ and $\Pi_k(0)=\varsigma_0^2I$. The offset is modeled as a random
walk, i.e., at every period $T=50$\,ms of the controller the filter keeps
$o_k$ and sets $\Pi_k\leftarrow\Pi_k+\varsigma_o^2\,T\,I$. The vector between
the two
antennas is estimated by
\begin{equation*}
	y_k = \hat z_k+d_a\left(\ee^{\iota\hat\theta_i}-\ee^{\iota\hat\theta_j}
	\right),
\end{equation*}
and, with $g_k=y_k/|y_k|$, each measured distance $\ell_k$ corrects $o_k$
along $g_k$, i.e., along the line between the antennas:
\begin{align*}
	s_k &= g_k^{\top}\Pi_kg_k+\varsigma_\ell^2, \\
	o_k &\leftarrow o_k+\frac{\ell_k-|y_k|}{s_k}\,\Pi_kg_k, \\
	\Pi_k &\leftarrow \Pi_k-\frac{1}{s_k}\,\Pi_kg_kg_k^{\top}\Pi_k.
\end{align*}
A distance with $(\ell_k-|y_k|)^2>9\,s_k$ is discarded. We use
$\varsigma_0=3$\,cm,
$\varsigma_o=4$\,mm/$\sqrt{\text{s}}$ and
$\varsigma_\ell=10$\,cm. Note that one distance corrects $o_k$
only along $g_k$; the other
direction is corrected as $g_k$ turns. The signals $w$ and $\dot w$, and
the products $\langle\tau_k(w),\phi_k\rangle$ that (\ref{eq: w}) needs,
travel through the same network.
\begin{remark}
	\label{rem: origin}
	Only the difference $\hat x_i-\hat x_j$ enters the estimate $\hat z_k$;
	hence, the origin of the estimates $\hat x_i$ is arbitrary, and it is
	neither measured nor estimated. In particular, $\hat x_i(0)=\bar p_i$ is
	only a convention of our implementation, since any other choice with
	$\hat x_i(0)-\hat x_j(0)=\bar p_i-\bar p_j$ for every edge
	$\mathcal{E}_k=(i,j)$ gives the same $\hat z_k$.
\end{remark}

\emph{The setup.} We place each robot $i$ by hand on its mark $\bar p_i$ on
the floor; the four marks are on a line, $0.6$\,m apart, and the
four robots have the same heading. We set $k_w=5$\,s$^{-1}$ in
(\ref{eq: w}), and the nominal rate (\ref{eq: nuspeed}) with the constant
commanded speed $v_{\text{ref}}=0.15$\,m/s and
$\nu_{\max}=0.2$\,s$^{-1}$. In the robots, the
difference between two samples that gives $\dot\theta_{d,i}$ is low-pass
filtered with a time constant of $0.25$\,s, and once the reference is
at the end of the path, i.e., $w\geq1$, robot $i$ rests while
$|u_i|<0.05$\,m/s.

\emph{From a line to a square with half a turn.} The reference path
$z^*(w)$ takes the line $\bar p$ to a square $p^*$ of side
$0.6$\,m while the team makes half a turn, so that the robots that
start at one end of the line finish at the opposite side of the square;
$z^*(w)=B^{\top}p(w)$ with the recipe (\ref{eq: recipe}) for
$\vartheta=-180^\circ$ and $\gamma=1$. For the pairs that do not sense
each other, let us also write $z^*_{ij}(w):=a_{ij}^{\top}z^*(w)$. The tolerance
of $z^*$ is
$\Delta^*=0.34$\,m, its smallest clearance $c^*_{ij}$ is
$0.42$\,m among the sensed pairs and $0.60$\,m among the other
pairs, and the nominal rate (\ref{eq: nuspeed}) alone takes $w$ to $1$ in
$17.3$\,s. Fig.~\ref{fig: xp} depicts the experiment.

The frames of Fig.~\ref{fig: xp}(a) are the record of the experiment that
does not come from the robots. Measured in the video, with the tiles as the
scale, neighboring robots start between $0.59$ and
$0.61$\,m apart on the line, and the four robots finish on a
square whose sides are between $0.51$ and
$0.57$\,m. In Fig.~\ref{fig: xp}(b), the estimated relative
position of each pair, neighbors or not, follows its reference path
$z^*_{ij}(w)$
around the red disc where two robots would crash. The path
parameter
$w$ reaches $1$ at
$t=19.5$\,s, i.e., later than the $17.3$\,s of the nominal
rate alone, since the path parameter waits for the robots. The error
$\|\phi\|$ that the root calculates from the estimates never exceeds
$4.0$\,cm, and it stays below $1.1$\,cm for
$5\leq t\leq15$\,s. At the end, the robots rest, and
$\|\phi\|$ grows again up to $3.4$\,cm, since the filter keeps
correcting $o_k$ with the measured distances. No estimated distance is smaller
than $0.42$\,m among the sensed pairs, and than
$0.59$\,m among the other pairs, and (\ref{eq: lemma}) in
Lemma~\ref{lem: pairs} with $\|\phi\|=4.0$\,cm bounds the estimated
distances from below by $0.38$\,m, more than the
$0.15$\,m at which two robots crash. Note that the controller does
not use the distances between the robots that do not sense each other. All
the distances that the network measures are a check of the estimates: at
the end of the experiment, the six measured distances agree within
$9.6$\,cm with the distances between the antennas calculated from
$\hat z_k$ and $\hat\theta_i$.

\section{Discussion}
\label{sec: dis}
\subsection{What the formulation enables}
\emph{Two broadcast signals command the maneuver.} An operator or a supervisor
decides with the command $c$ how the team travels along the path and with the
common velocity $v_c$ where the team goes, without knowing where the robots are,
e.g., a team that waits
in front of a passage until the passage is clear, and then crosses the passage
as a column.

\emph{No absolute positions.} The robots only need the relative positions of
their neighbors and a common orientation. Therefore, the formulation fits
teams that work where absolute positioning is not available or not accurate
enough, with onboard relative positioning, also while the wind or a current
drifts the whole team.

\emph{Robots that track no speed.} Since the reference reacts to the relative
positions, the team adapts to robots that are slower than commanded, stopped or
saturated, without identifying these robots. Hence, the robots need no speed
loop,
which is the setting of guiding vector fields for a single vehicle; in
particular, robots driven without encoders, or robots of different speeds,
can form a team.

\emph{Closed paths.} Persistent coverage and displays need formations that turn,
expand and contract, or cycle through several shapes for as long as the task
lasts, i.e., the closed paths of Section~\ref{sec: closed}.

\emph{Libraries of transitions.} A transition has its clearances and its
tolerance calculated before the maneuver. Transitions between the shapes of a
catalog can then be certified once and concatenated: when the reference
reaches the end of one transition, the next one starts there, and its bounds
hold as soon as the error is below its tolerance.

\emph{Other formations.} The key facts are that the pairs are functions of
the sensed quantities and that the converging term is the standard formation
law. We expect the same construction for formations defined by distances or
bearings, with their own laws as converging terms.

\subsection{Limitations}
\label{sec: lim}
\emph{One robot integrates the path parameter.} In the analysis, $w$ is
integrated by one robot, and the other robots receive $w$ and $\dot w$
without delay. The other strategies of Section~\ref{sec: controller}, i.e.,
the distributed computation of the path parameter, are future work.

\emph{Rules that every robot knows before the maneuver.} The reference
path needs the graph, the reference shape $p^*$ and a nominal initial
configuration $\bar p$. As in Assumption~\ref{as: set}, they are generated
by rules that every robot evaluates from $N$, i.e., they belong to the
design before the maneuver, and no central computer decides them. In
return, the team must start close to a configuration that the rules
generate, i.e., in the set $\mathcal{Z}_0$.

\emph{Conservative bounds.} The bound of Corollary~\ref{cor: set} is
conservative in large teams, e.g., with equal radii it requires
$\delta_k<\Delta^*/\sqrt{|\mathcal{E}|}$, and in the ring of
Section~\ref{sec: many} the robots come no closer than
$0.79$\,m, against the bound of $0.44$\,m for ideal single
integrators. For unicycles, the guarantees are conditional on the alignment of
the headings
and on a small spread of the speeds among the robots
(Proposition~\ref{pro: uni}), which are conservative as well, and vehicles
that cannot stop are not covered. Moreover, the gain $k_w$ is a compromise
between a small lag and a fast maneuver, as discussed in
Section~\ref{sec: slower}.

\emph{Sophisticated failures are not handled.} The path parameter waits for
robots that are slow or stopped, and in Section~\ref{sec: many} the team
copes with robots that freeze one after another, although we only illustrate
this case by simulations and its guarantees are future work. At the moment, we
do not handle
failures that are more sophisticated than a freeze, e.g., a robot that
moves in a wrong direction or that reports wrong measurements. Detecting
such a robot, and deciding how the rest of the team reacts, are future
work.

\emph{The design of the reference path.} The recipe (\ref{eq: recipe}) is
one design that every robot calculates, but it expands the formation when
the reference shape scrambles the relative positions, and its paths are not
short. Designing a short reference path with a large tolerance is a
multi-robot path planning problem in the relative coordinates without the
collision set (\ref{eq: C}), i.e., in $\mathcal{Z}\setminus\mathcal{C}$.
The geometric path of a planned trajectory
\cite{turpin2014capt,honig2018trajectory,luis2019trajectory} or of a braid
\cite{diazmercado2017multirobot}, i.e., without its time parametrization, is a
candidate for $z^*(w)$ if it satisfies Definition~\ref{def: path}. The
exploration of this connection is left for
future work.

\section{Conclusions}
\label{sec: con}
We have formulated displacement-based formation control as a path-following
problem in the relative coordinates of the team. The designer chooses a path
for the sensed relative positions, and the robots follow it with a guiding
vector field that they calculate from relative measurements and one shared
scalar, whose converging term is the classical law. The path-following error
converges exponentially and every pair of robots, neighbors or not, has a lower
bound on its distance that is known before the maneuver, whatever the
evolution of the path parameter is; thus, its evolution is a design input.
The classical law is the particular case whose path is imposed by the
initial condition and the graph and traveled in open loop. One path serves
a ball of initial conditions, and a recipe reaches the largest ball for any
graph. Unicycles controlled at the center of their axles follow the field
by aligning their headings with it. Future work will address the
limitations of Section~\ref{sec: lim}, and it will consider experiments
with larger teams and with the scenarios that we have simulated, and
formations in three dimensions with drones that carry AEROSENSE.

\appendices
\section{Proof of Theorem~\ref{thm: main}}
\label{app: main}
The closed loop of $p$ and $w$ is locally Lipschitz in the state, since
$\tau$ is locally Lipschitz and $\nu$ is Lipschitz, and piecewise continuous in
time; hence, its solution exists and is unique on a maximal interval. From
Lemma~\ref{lem: closed} and (\ref{eq: w}), the error dynamics are
\begin{equation}
	\dot\phi=\dot z-\tau\dot w=-kL_e\phi,
	\label{eq: phidot}
\end{equation}
where the terms with $\dot w$ have canceled. Both $z$ and $z^*(w)$ are in
$\mathcal{Z}$, so $\phi=B^{\top}e$ for some $e\perp\mathbf{1}_N$, and
$\phi^HL_e\phi=e^HL^2e\geq\lambda_2e^HLe=\lambda_2\|\phi\|^2$. Therefore,
$V=\frac{1}{2}\|\phi\|^2$ satisfies
$\dot V=-k\phi^HL_e\phi\leq-k\lambda_2\|\phi\|^2$, which gives i). Since
$g\|\tau\|\leq\frac{1}{2}$, the last term of (\ref{eq:
w}) is bounded by $\frac{k_w}{2}\|\phi(0)\|$ and $\nu$ grows at most linearly;
hence, $w$, $z=z^*(w)+\phi$ and $p$, whose centroid is constant according to
Lemma~\ref{lem: closed}, are bounded on bounded intervals, and the solution
exists for all $t\geq0$. Item ii) follows from Lemma~\ref{lem: pairs} and i).
For iii), $\phi\equiv0$ solves (\ref{eq: phidot}), and then $\dot w=c\,\nu(w)$
in (\ref{eq: w}). For iv), the right-hand side of (\ref{eq: bound}) is
positive since $\|\phi(0)\|<\Delta^*\leq c^*_{ij}/\sqrt{r_{ij}}$. For the same
reason,
$|a_{ij}^{\top}\phi(t)|\leq\sqrt{r_{ij}}\,\|\phi(t)\|<c^*_{ij}
\leq|a_{ij}^{\top}z^*(w(t))|$,
so the angle between $p_i-p_j=a_{ij}^{\top}z^*(w)+a_{ij}^{\top}\phi$ and
$a_{ij}^{\top}z^*(w)$ is smaller than $\pi/2$.

For v), let $\eta(t):=\frac{k_w}{2}\|\phi(0)\|\ee^{-k\lambda_2t}$, so that $\dot
w\geq\nu(w)-\eta(t)$ for $t\geq t_c$. Since $\nu\geq0$, we have that
$w(t)\geq\underline{w}:=w(t_c)-\frac{k_w}{2k\lambda_2}\|\phi(0)\|$. Given
$\epsilon>0$, let $\nu_\epsilon>0$ be the minimum of $\nu$ on
$[\underline{w},1-\epsilon]$, and let $T_\epsilon\geq t_c$ be such that
$\eta(T_\epsilon)\leq\nu_\epsilon/2$. For $t\geq T_\epsilon$ we have that $\dot
w\geq\nu_\epsilon/2$ whenever $w\leq1-\epsilon$; hence, $w$ reaches $1-\epsilon$
in finite time and does not return below it. Since $z^*(w)=z_f$ for $w\geq1$ and
$\|z^*(w)-z_f\|\leq\epsilon\max_{v\in[1-\epsilon,1]}\|\tau(v)\|$ for
$w\in[1-\epsilon,1]$, we conclude that $z^*(w(t))\to z_f$, and so does
$z=z^*(w)+\phi$. If $\nu\geq\nu_{\min}$ for all $w\leq1$, the same argument with
$\nu_{\min}$ in the place of $\nu_\epsilon$ gives a finite time $T$ at which
$w=1$. For $w\geq1$ the path is constant, i.e., $\tau=0$ and $\dot
w=\nu(w)\geq0$, so $w(t)\geq1$ for all $t\geq T$; then, $f=0$ and $z^*(w)=z_f$
in (\ref{eq: u}), which is the classical law, and $\|z-z_f\|=\|\phi\|$.

\section{Proof of Proposition~\ref{pro: classical}}
\label{app: classical}
Let $z_0-z_f=\sum_l\alpha_lv_l$ with the eigenvectors of (\ref{eq: zmodes}).
Since $\ee^{-kL_et(w)}v_l=(1-w)^{k\lambda_l/\kappa}v_l$ for $w<1$, we can write
(\ref{eq: clpath}) as
\begin{equation}
	z^*(w) = z_f + \sum_l\alpha_l\,(1-w)^{\frac{k\lambda_l}{\kappa}}\,v_l,
	\label{eq: modes}
\end{equation}
where all the exponents are not smaller than two; hence, $z^*$ is
continuously differentiable on $\mathbb{R}$ with a locally Lipschitz
derivative, $z^*(0)=z_0$, and it joins the constant $z_f$ at $w=1$ with
$\tau(1)=0$. For $w<1$, the tangent of (\ref{eq: clpath}) is
$\tau(w)=-kL_e(z^*(w)-z_f)\frac{\mathrm{d}t}{\mathrm{d}w}$ with
$\frac{\mathrm{d}t}{\mathrm{d}w}=\frac{1}{\kappa(1-w)}$, and we arrive at
\begin{equation}
	\nu(w)\tau(w) = -kL_e\left(z^*(w)-z_f\right),
	\label{eq: key}
\end{equation}
which also holds for $w\geq1$, where both sides are zero. Since
$(B^\dagger)^{\top}B^{\top}=BB^\dagger$ is the orthogonal projector onto $\image
B$,
from (\ref{eq: f}) and (\ref{eq: key}) we have that $\nu f=-kBB^\dagger
B(z^*-z_f)=-kB(z^*-z_f)$. Since $\dot w=\nu(w)$ for $c=1$ and $k_w=0$, the
compact form of (\ref{eq: u}) is
$u=-kB(z^*(w)-z_f)-kB(z-z^*(w))=-kB(z-z_f)$, which is the classical law
(\ref{eq: ucl}).

Conversely, for $w=1$ we have that $\dot w=\nu=0$ and $z^*=z_f$ in (\ref{eq:
u}), i.e., $u=-kB(z-z_f)$. If $u$ does not depend on $w$, then
$\nu(w)f(w)=-kB(z^*(w)-z_f)$ for all $w$, and multiplying by $B^{\top}$ we
arrive at
(\ref{eq: key}), which for $w<1$ is a linear differential equation for $z^*(w)$
whose solution with $z^*(0)=z_0$ is (\ref{eq: clpath}).

\section{Proof of Proposition~\ref{pro: wait}}
\label{app: wait}
Let us define
\begin{equation}
	\begin{aligned}
		F^\pm(w) := {} & \nu(w) +
		k_w\,g(w)\big\langle\tau(w),z^*(w_1)-z^*(w)\big\rangle\\
		& \pm k_w\,g(w)\,\|\tau(w)\|\,\varepsilon,
	\end{aligned}
	\label{eq: Fpm}
\end{equation}
together with $w^+:=\inf\{w\geq w_1 : F^+(w)\leq0\}$ and $w^-:=\sup\{w\leq
w_1 : F^-(w)\geq0\}$, where $w^+=\infty$ and $w^-=-\infty$ if the
corresponding set is empty, and
\begin{equation}
	e^\dagger := \varepsilon +
	\sup_{w\in[w^-,w^+]}\|z^*(w)-z^*(w_1)\|.
	\label{eq: edagger}
\end{equation}
We prove that $w(t)\in[w^-,w^+]$ during the stop. During the stop,
$z(t)=z(t_1)=z^*(w_1)+\phi(t_1)$; hence,
$\phi(t)=z^*(w_1)-z^*(w(t))+\phi(t_1)$, and (\ref{eq: w}) with $c=1$ reads
\begin{equation*}
	\begin{aligned}
		\dot w = {} & \nu(w)+
		k_w\,g(w)\big\langle\tau(w),z^*(w_1)-z^*(w)\big\rangle\\
		& +k_w\,g(w)\big\langle\tau(w),\phi(t_1)\big\rangle,
	\end{aligned}
\end{equation*}
where
$|\langle\tau(w),\phi(t_1)\rangle|\leq\|\tau(w)\|\,\varepsilon$. Therefore,
$F^-(w)\leq\dot w\leq F^+(w)$ with the locally Lipschitz functions (\ref{eq:
Fpm}). Let $y^+(t)$ be the solution of $\dot y=F^+(y)$ with $y^+(t_1)=w_1$.
Since $F^+(w_1)\geq0$, $y^+$ does not decrease, and it cannot cross $w^+$:
either $w^+=\infty$, or $F^+(w^+)=0$ by continuity, i.e., $w^+$ is an
equilibrium. The comparison lemma \cite{khalil2002nonlinear} gives $w(t)\leq
y^+(t)\leq w^+$. Similarly, the solution $y^-$ of $\dot y=F^-(y)$ from $w_1$
is monotone and stays above $w^-$: if $F^-(w_1)\geq0$, then $w^-=w_1$ and $y^-$
does not decrease; otherwise, $y^-$ decreases towards the first zero of $F^-$
below $w_1$, which is $w^-$. Hence, $w(t)\geq y^-(t)\geq w^-$, and
$\|\phi(t)\|\leq e^\dagger$ follows from $\|\phi(t)\|\leq\|\phi(t_1)\|+
\|z^*(w_1)-z^*(w(t))\|$. Finally, from $t_2$ on the robots obey (\ref{eq:
dyn}) again, and Theorem~\ref{thm: main} applies with the initial time $t_2$
and $\|\phi(t_2)\|\leq e^\dagger$, which gives (\ref{eq: boundwait}).
Note that $F^+$ starts positive at $w_1$, and as the reference leaves the team
behind, the inner product in (\ref{eq: Fpm}) becomes negative until it cancels
the nominal rate at $w^+$. For a small lag we have that
$\langle\tau(w),z^*(w_1)-z^*(w)\rangle\approx-\|\tau\|^2(w-w_1)$; hence, the
reference stops at a distance of about
$2\varepsilon+\frac{\nu(1+\|\tau\|^2)}{k_w\|\tau\|}$ from the team, which is
approximately $2\varepsilon+\frac{v_{\text{ref}}}{k_w}\frac{\|\tau\|}{F}$ for
the nominal rate (\ref{eq: nuspeed}) and a long tangent.

\section{Proof of Proposition~\ref{pro: slower}}
\label{app: slower}
Let us define the constants of the path and the nominal rate
$\bar\nu_1:=\sup_w\nu(w)\|f(w)\|$, $\bar\nu_2$ as in (\ref{eq:
phibarcommon}), and $\bar\nu_3:=\sup_w\nu(w)\|\tau(w)\|$, together with
$\bar v_c:=\sup_t|v_c(t)|$,
\begin{equation}
	\begin{aligned}
		a &:= \sqrt{\lambda_N}\,\big(\xi(\bar\nu_1+\sqrt{N}\,\bar v_c)+
		\sqrt{N}\,\varepsilon\big),\\
		b &:= (1-\rho_{\min})\,\bar\nu_2^2/(4k_w),
	\end{aligned}
	\label{eq: slowconst}
\end{equation}
and
\begin{equation}
	\bar\phi := \frac{a+\sqrt{a^2+4\mu b}}{2\mu},
	\label{eq: phibar}
\end{equation}
which increases with $a$ and $b$ and decreases with $\mu$, and vanishes if
$\xi=\varepsilon=0$ and $\rho_{\min}=1$.
With (\ref{eq: uvc}) and (\ref{eq: execution}), the compact form of the
velocities is $\dot p=D(v_c\mathbf{1}_N+\dot wf-kB\phi)+e$, where
$D:=\mathrm{diag}(\rho_i)$. Let us write $D=\rho_cI+(D-\rho_cI)$, where
$\|D-\rho_cI\|\leq\xi$. Since $B^{\top}f=\tau$ and $B^{\top}\mathbf{1}_N=0$,
we have
that
\begin{equation*}
	\begin{aligned}
		\dot\phi = {} & \dot z-\tau\dot w = -(1-\rho_c)\,\dot
		w\,\tau-kB^{\top}DB\phi\\
		& +B^{\top}(D-\rho_cI)(v_c\mathbf{1}_N+\dot wf)+B^{\top}e.
	\end{aligned}
\end{equation*}
Let $V=\frac{1}{2}\|\phi\|^2$ and $x:=\langle\tau,\phi\rangle$. Firstly,
$\real\{\phi^HB^{\top}DB\phi\}=\sum_i\real\{\rho_i\}|(B\phi)_i|^2\geq\rho_{\min}
\|B\phi\|^2\geq\rho_{\min}\lambda_2\|\phi\|^2$, as in Appendix~\ref{app: main}.
Secondly, with $\dot w=c\nu+k_wgx$ and $|c|\leq1$,
\begin{equation*}
	\begin{aligned}
		-(1-\rho_c)\,\dot w\,x &= -(1-\rho_c)\big(k_wgx^2+c\nu x\big)\\
		&\leq\frac{(1-\rho_{\min})\,\nu^2}{4k_wg}\leq b,
	\end{aligned}
\end{equation*}
since $k_wgx^2+c\nu x\geq-c^2\nu^2/(4k_wg)$ and $1/g=1+\|\tau\|^2$. Thirdly,
$\|f\|\leq\|\tau\|/\sqrt{\lambda_2}$, since the smallest singular value of $B$
is $\sqrt{\lambda_2}$, and $g\|\tau\|^2\leq1$; hence, $|\dot
w|\|f\|\leq\nu\|f\|+
k_wg\|\tau\|^2\|\phi\|/\sqrt{\lambda_2}
\leq\bar\nu_1+k_w\|\phi\|/\sqrt{\lambda_2}$,
and with $\|B\phi\|\leq\sqrt{\lambda_N}\|\phi\|$ the last two terms of
$\dot\phi$ contribute at most $\sqrt{\lambda_N}\|\phi\|\big(\xi(\sqrt{N}
\bar v_c+\bar\nu_1+k_w\|\phi\|/\sqrt{\lambda_2})+\sqrt{N}\varepsilon\big)$ to
$\dot V$. Altogether, $\dot V\leq-\mu\|\phi\|^2+a\|\phi\|+b$, which is negative
whenever $\|\phi\|>\bar\phi$, the positive root of $-\mu y^2+ay+b$. Hence, the
ball of radius $\max\{\|\phi(0)\|,\bar\phi\}$ is invariant, and every ball of
radius larger than $\bar\phi$ is reached in finite time. For $k_w=0$, the
second step is replaced by $-(1-\rho_c)c\nu x\leq(1-\rho_{\min})\nu\|\tau\|
\|\phi\|$, which gives $\dot V\leq-k\rho_{\min}\lambda_2\|\phi\|^2+
(a+(1-\rho_{\min})\bar\nu_3)\|\phi\|$, i.e., the reference driven by time
keeps the ultimate bound
\begin{equation}
	\frac{a+(1-\rho_{\min})\bar\nu_3}{k\rho_{\min}\lambda_2}.
	\label{eq: phibartime}
\end{equation}

\section{Proof of Proposition~\ref{pro: recipe}}
\label{app: recipe}
Since $h$ is constant outside $[0,1]$ and its first and second derivatives
vanish at $0$ and $1$, the curve (\ref{eq: recipe}) is twice continuously
differentiable, it equals $\bar p$ for $w\leq0$ and $p^*$ for $w\geq1$, and it
has zero centroid; hence, $z^*=B^{\top}p$ is a transition from $\bar z$ to
$z_f$.
For $w\in[0,\frac{1}{3}]$ we have that $h_2=h_3=0$, so
$|p_i-p_j|=(1+(\gamma-1)h_1)|\bar d_{ij}|$ grows from $|\bar d_{ij}|$. For
$w\in[\frac{1}{3},\frac{2}{3}]$ we have that $\zeta=\gamma$, and the factor
$\ee^{\iota\vartheta h_2}$ does not change the distances, so
$|p_i-p_j|=\gamma\,|(1-h_2)\bar d_{ij}+h_2\,\ee^{-\iota\vartheta}d^*_{ij}|$,
whose minimum over $h_2\in[0,1]$ is $\gamma\,m_{ij}(\vartheta)$. For
$w\in[\frac{2}{3},1]$ we have that $h_2=1$, so
$|p_i-p_j|=(\gamma-(\gamma-1)h_3)|d^*_{ij}|$ decreases to $|d^*_{ij}|$. This
gives (\ref{eq: crecipe}). The segment from $\bar d_{ij}\neq0$ to
$\ee^{-\iota\vartheta}d^*_{ij}\neq0$ contains the origin only if
$\ee^{-\iota\vartheta}d^*_{ij}$ is a negative multiple of $\bar d_{ij}$, i.e.,
for one angle $\vartheta$ modulo $2\pi$ per pair. Finally,
$\Delta^*=\min_{i<j}c^*_{ij}/\sqrt{r_{ij}}$ splits into the three minima, with
$a_{ij}^{\top}\bar z=\bar d_{ij}$ and $a_{ij}^{\top}z_f=d^*_{ij}$, and no path
from
$\bar z$ to $z_f$ has a tolerance larger than $\min\{\Delta(\bar
z),\Delta(z_f)\}$, since it contains both points.

\bibliographystyle{IEEEtran} \bibliography{references}

\end{document}